\documentclass{article}
\usepackage{roboquiz-report}
\quizpalette{duo}
\let\cite\citep
\definecolor{cogblue}{HTML}{2E6BAD}
\definecolor{execorange}{HTML}{D67820}
\definecolor{evoteal}{HTML}{168C7C}
\definecolor{referencefill}{RGB}{255,250,218}
\definecolor{trackfill}{RGB}{233,240,246}
\newcommand{\trackicon}[1]{\raisebox{-0.4\height}{\includegraphics[width=5.5mm]{assets/t#1.png}}}
\newcommand{\reporttitle}{RoboQuiz 1.0}
\newcommand{\reportsubtitle}{Towards General Physical Agents}
\title{\reporttitle}
\quizsubtitle{\reportsubtitle}
\newcommand{\quizauthorsep}{\hspace{.8em}}
\author{
  \quizauthor{1,*}{Xiaobao Wei}\quizauthorsep
  \quizauthor{1,*}{Weimin Ouyang}\quizauthorsep
  \quizauthor{1,2,*}{Bohua Zhang}\quizauthorsep
  \quizauthor{2,*}{Hao Jiang}\quizauthorsep
  \quizauthor{1,*}{Jixian Wu}\quizauthorsep
  \quizauthor{2,*}{Ziyi Wang}\quizauthorsep
  \quizauthor{2,*}{Zhimo Song}\quizauthorsep
  \quizauthor{3,*}{Yang Ding}\\
  \quizauthor{1,4,*}{Yichen Guo}\quizauthorsep
  \quizauthor{1,2}{Tinghao Wang}\quizauthorsep
  \quizauthor{1}{Jiajun Cao}\quizauthorsep
  \quizauthor{1}{Sixiang Chen}\quizauthorsep
  \quizauthor{1}{Siyuan Qian}\\
  \quizauthor{1,14}{Zezhong Qian}\quizauthorsep
  \quizauthor{1}{Tongxian Qin}\quizauthorsep
  \quizauthor{1,4}{Kai Tang}\quizauthorsep
  \quizauthor{1}{Qingpo Wuwu}\\
  \quizauthor{3}{Zitong Bai}\quizauthorsep
  \quizauthor{5}{Jiapeng Chen}\quizauthorsep
  \quizauthor{5}{Rui Qian}\quizauthorsep
  \quizauthor{6}{Yilong Chen}\quizauthorsep
  \quizauthor{6}{Haoran Li}\quizauthorsep
  \quizauthor{7}{Yinda Chen}\quizauthorsep
  \quizauthor{8}{Zhisheng Chen}\quizauthorsep
  \quizauthor{8}{Hao Yuan}\\
  \quizauthor{9}{Xilin Dai}\quizauthorsep
  \quizauthor{10}{Meihao Fan}\quizauthorsep
  \quizauthor{11}{Daiwei Hong}\quizauthorsep
  \quizauthor{11}{Yuechen Luo}\quizauthorsep
  \quizauthor{12}{Ying Li}\quizauthorsep
  \quizauthor{13}{Xiaoyu Liu}\quizauthorsep
  \quizauthor{15}{Zeyi Sun}\quizauthorsep
  \quizauthor{16,17}{Dongli Wu}\quizauthorsep
  \quizauthor{18}{Pengyu Yan}\\
  \quizauthor{1,\dagger}{Shanghang Zhang}}
\quizlogo[https://roboquiz.github.io/]{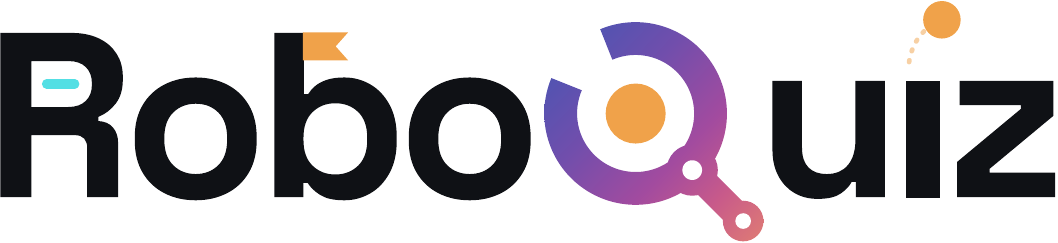}
\quizdate{December 2026}
\quizteam{RoboQuiz Team}
\quizauthorsfronttrue
\quizaffiliations{%
  \quizaffil{1}{State Key Laboratory of Multimedia Information Processing, School of Computer Science, Peking University}\quad
  \quizaffil{2}{University of Electronic Science and Technology of China}\quad
  \quizaffil{3}{Beihang University}\quad
  \quizaffil{4}{Nanyang Technological University}\quad
  \quizaffil{5}{Fudan University}\quad
  \quizaffil{6}{The University of Hong Kong}\quad
  \quizaffil{7}{University of Science and Technology of China}\quad
  \quizaffil{8}{Chinese Academy of Sciences}\quad
  \quizaffil{9}{The Chinese University of Hong Kong}\quad
  \quizaffil{10}{Renmin University of China}\quad
  \quizaffil{11}{Tsinghua University}\quad
  \quizaffil{12}{The Hong Kong University of Science and Technology}\quad
  \quizaffil{13}{Tianjin University}\quad
  \quizaffil{14}{Xi'an Jiaotong University}\quad
  \quizaffil{15}{Shanghai Jiao Tong University}\quad
  \quizaffil{16}{National University of Singapore}\quad
  \quizaffil{17}{The Hong Kong University of Science and Technology (Guangzhou)}\quad
  \quizaffil{18}{Zhejiang University}}
\quizinstitutions{%
  \quizinst{1}{pku}{PKU}
  \quizinst{2}{uestc}{UESTC}
  \quizinst{3}{buaa}{BUAA}
  \quizinst{4}{ntu}{NTU}
  \quizinst{5}{fdu}{FDU}
  \quizinst{6}{hku}{HKU}
  \quizinst{7}{ustc}{USTC}
  \quizinst{8}{cas}{CAS}
  \quizinst{9}{cuhk}{CUHK}
  \quizinstbreak
  \quizinst{10}{ruc}{RUC}
  \quizinst{11}{thu}{THU}
  \quizinst{12}{hkust}{HKUST}
  \quizinst{13}{tju}{TJU}
  \quizinst{14}{xjtu}{XJTU}
  \quizinst{15}{sjtu}{SJTU}
  \quizinst{16}{nus}{NUS}
  \quizinst{17}{hkust-gz}{HKUST(GZ)}
  \quizinst{18}{zju}{ZJU}}
\quizlinks{%
  \quizlink{\faGlobe}{Project page}{https://roboquiz.github.io/}{roboquiz.github.io}\quizlinksep
  \quizlink{\faGithub}{Code}{https://github.com/roboquiz/roboquiz}{github.com/roboquiz/roboquiz}%
  \par\vspace{4pt}%
  \quizlink{\faDatabase}{Hugging Face}{https://huggingface.co/datasets/roboquiz/roboquiz}{roboquiz/roboquiz}\quizlinksep
  \quizlink{\faDatabase}{ModelScope}{https://modelscope.cn/datasets/roboquiz/roboquiz}{roboquiz/roboquiz}}

\hypersetup{pdftitle={\reporttitle: \reportsubtitle},
  pdfauthor={Xiaobao Wei, Weimin Ouyang, Bohua Zhang, Hao Jiang, Jixian Wu, Ziyi Wang, Zhimo Song, Yang Ding, Yichen Guo, Jiajun Cao, Sixiang Chen, Siyuan Qian, Zezhong Qian, Tongxian Qin, Kai Tang, Qingpo Wuwu, Zitong Bai, Jiapeng Chen, Rui Qian, Yilong Chen, Haoran Li, Yinda Chen, Zhisheng Chen, Hao Yuan, Xilin Dai, Meihao Fan, Daiwei Hong, Yuechen Luo, Ying Li, Xiaoyu Liu, Zeyi Sun, Dongli Wu, Pengyu Yan, Shanghang Zhang}}

\begin{document}
\maketitle
\begin{abstract}
A general physical agent must understand a goal, anticipate the consequences of its actions, and adapt as it acts. \textbf{RoboQuiz 1.0} evaluates these abilities across four tracks: embodied agency, physical foresight, simulation deployment, and real-world deployment. The simulation tracks share task goals and cases across visual, semantic, and behavioral shifts, as well as failure recovery. The hardware track uses independent physical trials. Correct task judgments do not guarantee successful execution. Higher visual fidelity is associated with lower end-effector error. In replay, showing a forecast does not reliably repair a failed plan. Grasp stability is more closely associated with simulation success than lower jerk. The five policy families tested in both settings rank differently in simulation and on hardware. RoboQuiz also uses a RUA-based evaluator to study execution failures and revise the control interface without changing the executor models. The revised interface increases task completions for all three executors on tasks held out from refinement.
\end{abstract}
{\centering
{\color{quizaccent}\rule{22pt}{.65pt}}\par\nobreak\vspace{5pt}
{\normalfont\itshape\fontsize{12}{16}\selectfont\color{quizink}
``You just can't differentiate between\\
a robot and the very best of humans.''\par}
\nobreak\vspace{7pt}
{\sffamily\fontsize{8.5}{11}\selectfont\color{quizmuted}
Isaac Asimov, \textit{I, Robot} (1950)\par}}
\clearpage
\begin{figure}[t]
\centering
\includegraphics[width=\linewidth]{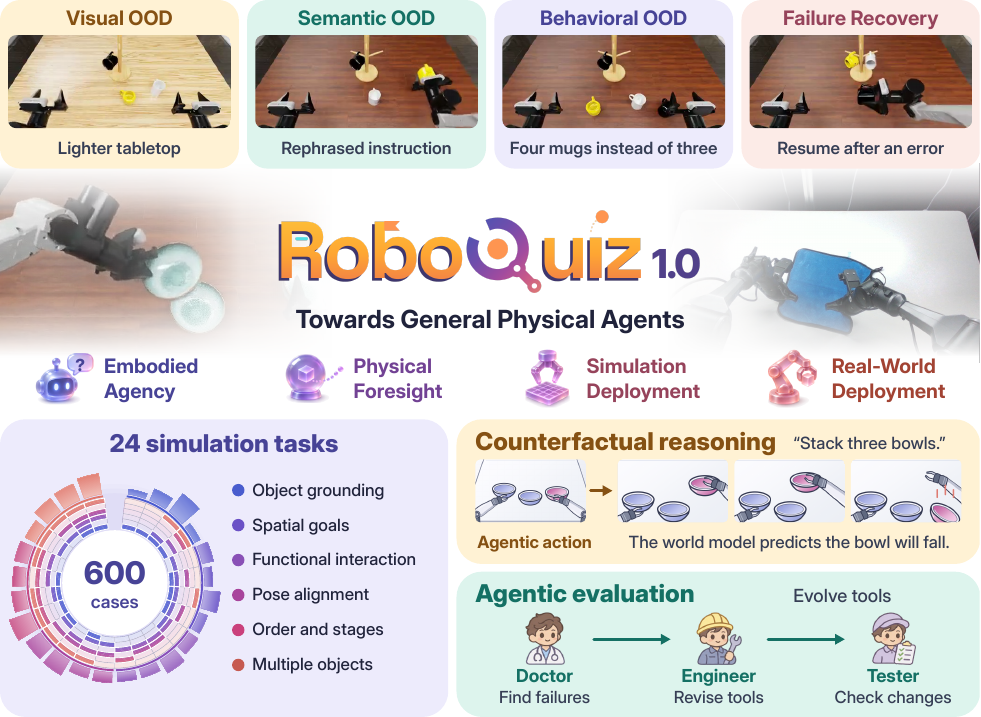}
\caption{\textbf{RoboQuiz 1.0 overview.}
The top row shows four variants of the mug-hanging task. The tabletop changes, the instruction is rephrased, a fourth mug is added, or the robot resumes after an error.
The first three tracks share 600 simulation cases across 24 tasks. Each task has five cases in each of the four conditions shown and five in the in-distribution setting. Real-world trials are independent. The wheel shows six overlapping task requirements. Outer bars indicate mean episode duration under the reference condition.}
\label{fig:overview}
\end{figure}

\section{Introduction}
\label{sec:introduction}
Consider a robot asked to put away the tools on a workbench. It must identify what belongs where, anticipate how a tool will move when grasped, and keep track of what remains to be done. If the tool slips, the robot has to recognize the change and find another way to finish. The breadth of these demands is what makes physical agency hard to measure: an agent can explain what to do and still leave the workbench untouched. A benchmark for general physical agents should reveal where that gap opens and give us a way to test how to close it.

Existing benchmarks have advanced the evaluation of scene understanding, action-conditioned prediction, and policy execution~\citep{majumdar2024openeqa,qin2025worldsimbench,liu2023libero,chen2025robotwin2,robodojo2026}, and broadened the range of embodiments and disruptions that can be tested~\citep{li2026embodiverse}. When benchmarks use different tasks and conditions, it is difficult to tell which capabilities matter for the same physical goal. Even a strong component score leaves an open question: can the system use that capability to produce a better action? Answering it calls for a benchmark that links what agents see, predict, and do, and preserves enough evidence to intervene when they fail.

We introduce \textbf{RoboQuiz 1.0} to assess complementary abilities under matched conditions and use execution evidence to improve physical agents (Fig.~\ref{fig:overview}).

\paragraph{One toolkit, all exams}
RoboQuiz evaluates vision-language agents, action-conditioned world models, robot policies, and integrated systems through the outputs each produces. Its four tracks, \textbf{Embodied Agency}, \textbf{Physical Foresight}, \textbf{Simulation Deployment}, and \textbf{Real-World Deployment}, cover perception and grounding, goal understanding and planning, state tracking and action-outcome prediction, and closed-loop control and recovery. Following RoboExam~\citep{ouyang2026roboexam}, the tasks combine six requirements: object grounding, spatial goals, functional interaction, pose alignment, order and stages, and multi-object coordination. A task such as storing tools can require several of these at once. The simulation tracks share task goals and case identities, so each system's strengths and response to change can be interpreted in the context of the same task. A separate hardware evaluation tests physical deployment.

An in-distribution reference anchors four contrasts: visual changes, rephrased goals, changed execution requirements, and recovery from a failed state. Each track scores a different kind of evidence. T1 pairs judgments with the agent's own execution. T2 compares visual fidelity with predicted motion and tests how agents use forecasts. T3 relates contact and motion measurements to policy success. T4 evaluates what carries over to physical deployment.

\paragraph{From Track 1 evaluation to improvement.}
A failed rollout contains evidence about what to change. Building on e2RUA~\citep{zhang2026e2rua}, an external evaluator diagnoses failures, revises the harness that connects an executor to the robot, and tests each revision with the same executor and protocol. For example, failed lifts motivate a pick skill that reports whether the gripper is holding an object. The final harness increases completions for three fixed executors on tasks excluded from refinement.

Section~\ref{sec:tasks} defines the shared evaluation setup. Section~\ref{sec:components} presents each track's scoring, results, and analysis. Section~\ref{rua:sec:evaluator} then uses Track~1 failure records to improve the interface around fixed models.

\section{Related work}
\paragraph{Measuring embodied capabilities and task completion.}
\emph{Embodied First Exam} gives a coding agent a choice of how to control a robot, including writing a controller or training a policy~\citep{wang2026efe}. \emph{Robots' Last Exam} derives long-horizon tasks from workplace procedures and scores their execution~\citep{robotslastexam2026}. A different organizing principle appears in Embodied Arena, whose leaderboards group results by benchmark and by capability across embodied question answering, navigation, and task planning~\citep{ni2025embodiedarena}. EmbodiVerse broadens evaluation across embodiments and tasks, including disruptions to embodiment information, sensing, and actuation~\citep{li2026embodiverse}. RoboQuiz contributes comparisons that link component measurements to execution. A world model forecasts what a specified action will do, while an agent or policy chooses the action to execute. Shared task specifications relate these distinct outputs. Paired episodes then connect an agent's judgments to its own actions, while restored-decision replay and fixed-executor interface studies test specific changes to the executing system.

\paragraph{Connecting an answer or a prediction to an action.}
OpenEQA and RoboVQA use questions about embodied scenes and events to evaluate what a model can infer~\citep{majumdar2024openeqa,sermanet2023robovqa}. EmbodiedBench and VLABench evaluate visually grounded action on interactive tasks~\citep{yang2025embodiedbench,zhang2025vlabench}. LIBERO, RoboTwin, and RoboDojo provide task suites for comparing policies~\citep{liu2023libero,chen2025robotwin2,robodojo2026}. For a robot that closes its gripper beside a cup, an answer about the cup's position and a record of where the gripper moved can distinguish two plausible explanations for the miss. RoboQuiz collects both from the same agent on its diagnostic panel. A related issue arises for world models. Prior work studies physical fidelity and action adherence~\citep{qin2025worldsimbench,chen2026worldecho}, and World-in-World measures whether model-based planning helps an agent complete a task~\citep{zhang2026worldinworld}. Our replay fixes the decision state and candidate plan, varies the future shown to the controller, and scores the action the controller subsequently executes.

\paragraph{Spatial grounding and scene representations.}
Open-vocabulary point-cloud detection and embodied occupancy prediction estimate object identity and scene geometry from observations~\citep{lu2023ov3det,wang2025embodiedocc}. Object and indoor reconstruction recover geometry at different scales~\citep{wei2023nto3d,wei2025omniindoor3d}. Gaussian representations support panoptic reconstruction and controllable rendering~\citep{wang2024plgs,wei2024gazegaussian}. These techniques estimate or render spatial structure. RoboQuiz asks whether an executor can use its observations to make a spatial judgment and complete the corresponding task.

\paragraph{Perception and planning under scene variation.}
Cross-domain detection addresses changes in the visual distribution~\citep{yu2022mttrans}. In driving, dynamic scene reconstruction and controllable synthetic data offer complementary ways to represent and vary the scene~\citep{wei2024emd,huang2024s3gaussian,zeng2025dream4drive}. Collaborative perception and planning distillation instead targets the coupling between two parts of the control pipeline~\citep{cao2026evodrivevla}. RoboQuiz uses matched task conditions to measure how scene variation propagates from perception to execution in tabletop manipulation.

\paragraph{Comparing successive versions of a system.}
Prompts, memory, and the tools an agent can call are subjects of optimization in their own right~\citep{hu2024adas,agrawal2025gepa,lee2026metaharness,yu2026robodoctor}. A change in task performance can therefore arise from the control software even when model weights remain fixed. Here, an initial and a revised interface are each paired with the same three executors and tested on tasks excluded from revision. This comparison measures how much of a change in the tools carries over to those tasks. Longer-term retention and the exchange of learned skills between agents remain open questions.

\section{Evaluation setting}
\label{sec:tasks}
RoboQuiz organizes evaluation around a shared task specification and linked execution records. Each simulation case identifies a physical goal, a starting configuration, and a condition specified before execution. Task, condition, and case identifiers connect the three simulation tracks while preserving their different observation and action interfaces. An agent's selected object, a world model's rendered future, and a policy's trajectory are interpreted against the corresponding task goal. The physical track supplies an independent deployment panel. Table~\ref{tab:tracks} summarizes the interfaces, and Table~\ref{tab:board} reports the leading entries. The diagnostic and intervention studies add episode-level and decision-level comparisons with their own case panels.
\begin{table}[!htb]
\centering\small
\caption{What each RoboQuiz track observes, produces, and measures. The three simulation tracks share the same cases. T4 uses independently constructed physical trials.}
\label{tab:tracks}
\renewcommand{\arraystretch}{1.23}
\begin{tabularx}{\linewidth}{@{}c l X X@{}}
\toprule
 & Track & Input and output & Evidence recorded \\
\midrule
\trackicon{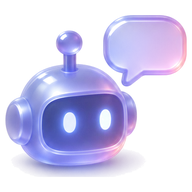} & Embodied Agency & Images, state, and instruction $\to$ robot tool calls & Probe answers, task progress, success \\
\trackicon{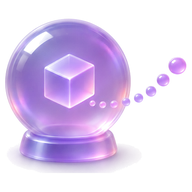} & Physical Foresight & Initial views and recorded actions $\to$ video & Video error and agreement with the reference gripper trajectory \\
\trackicon{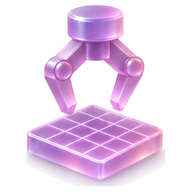} & Simulation Deployment & Observations and instruction $\to$ actions & Simulated object motion, subgoals, success \\
\trackicon{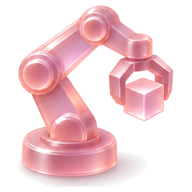} & Real-World Deployment & Physical observations $\to$ dual-arm actions & Verified subgoals and terminal outcomes on real robots \\
\bottomrule
\end{tabularx}
\end{table}
\subsection{Task design for contrasting capabilities}
The simulation suite covers 24 tabletop tasks on the dual-arm ARX X5 in Isaac Sim. The tasks span object selection, spatial placement, precision manipulation, and action conditioned on scene state. For example, \emph{place between references} requires inferring an unmarked destination, \emph{clear keyboard then close laptop} imposes a prerequisite, and \emph{hold button until cue} makes the release time depend on an external event.

\begin{figure}[!htb]
\centering
\includegraphics[width=.95\linewidth]{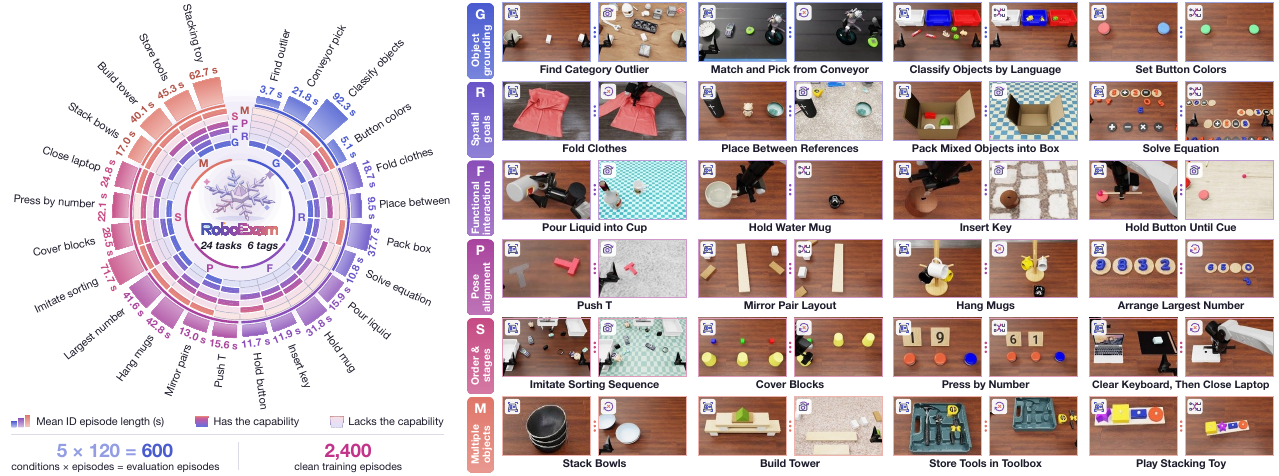}
\caption{Overlapping task requirements support comparisons of grounding, spatial relations, functional interaction, pose alignment, task stages, and multi-object control. Relational and state-dependent instructions complement insertion, stacking, deformable-object manipulation, and tool use.}\label{fig:suite}
\end{figure}
The six task requirements are object grounding, spatial goals, functional interaction, pose alignment, order and stages, and multiple objects. Tasks can exercise several requirements at once. Holding a mug upright while retaining liquid, for example, requires both continuous pose control and respecting the function of the container. In simulation, a task's terminal checker determines success. Subtask credit reflects completed stages and satisfied constraints.

\subsection{Demonstrations, interventions, and case identity}
The training collection contains 100 clean demonstrations per task, for 2,400 in total. Each demonstration links language, synchronized head and wrist observations, and robot actions. Actions are available in joint space and in a 20-dimensional absolute end-effector representation with three position coordinates, six rotation coordinates, and one gripper command per arm. We record both commanded targets and measured poses.

The simulation panel comprises 600 cases (24 tasks $\times$ 5 conditions $\times$ 5 cases). Task, condition, and case indices link the three tracks. In-distribution (ID) cases use source episodes outside the training set. Visual variation changes camera, lighting, appearance, or distractors. Semantic variation rewords the goal. Behavioral variation changes the required actions or how the scene responds. Recovery begins at the takeover state after replaying a recorded error prefix. T2 predicts the outcome of a supplied continuation. T1 and T3 choose and execute their own continuations.

\begin{figure}[!htb]
\centering
\includegraphics[width=.90\linewidth]{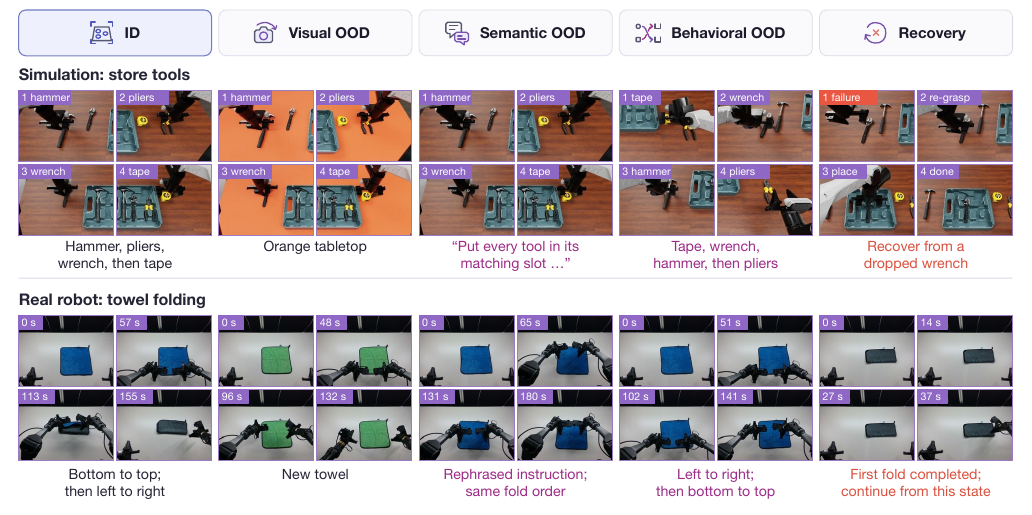}
\caption{A tool-storage task in simulation and towel folding on hardware illustrate the five condition families. A new tabletop changes appearance, whereas changing tool order changes the required program. The real towel continuation begins after an earlier fold. Physical and simulated cases use separate initializations.}\label{fig:conditions}
\end{figure}

\subsection{Evaluation populations}
The three simulation tracks share a 600-case panel. The real-world track uses 69 independently constructed physical cases spanning ordered button presses, towel folding, and puzzle insertion. Each leaderboard entry identifies the evaluated model or checkpoint, its observation and action interface, and its execution settings. Table~\ref{tab:scope} distinguishes the track panels from the experiments that use matched episodes, restored decisions, or held-out tasks.
\begin{table}[!htb]\centering\footnotesize
\caption{Evaluation panels and units of comparison. A case specifies a task, a condition, and an initialization or variant. An episode runs a system on a case. A replay restores a recorded decision within an episode.}
\label{tab:scope}
\begin{tabularx}{\linewidth}{@{}p{.20\linewidth}p{.33\linewidth}X@{}}\toprule
Evaluation & Comparison unit & Scope of the evidence \\ \midrule
Simulation tracks & 24 tasks, 5 conditions, 5 cases per task and condition & 600 registered cases per entry, linked by task, condition, and case identifiers across three interfaces.\\
System replay & Same recorded state, history, and proposed action & 200 decisions from 154 episodes. Subsequent action choices are checked against the local physical goal.\\
Hardware deployment & One physical case and its observed terminal state & Three tasks, 23 cases each per policy. Physical cases are constructed independently of simulation.\\
Capability diagnosis & One scene, an agent's answers, and its ensuing trajectory & 391 cases per VLM. The five models face the same diagnostic panel. Recovery measures execution after takeover.\\
Interface refinement & Initial and revised software with the same executor & 100 refinement cases per model and version. A separate 25-case panel on five excluded tasks tests transfer.\\
\bottomrule\end{tabularx}
\vspace{-3pt}
\end{table}
\FloatBarrier

The case registry links task specifications and initialization records to probe answers and tool calls in T1, reference and predicted videos in T2, and actions and state events in T3. Cross-track results are aggregated by task and condition. Real-robot records include the instruction, deployed configuration, observed outcome, and subgoal credits.

\section{Track results and analysis}
\label{sec:components}
Table~\ref{tab:board} summarizes the four track rankings. The tracks score different outputs: an agent's judgments and execution (T1), a predicted future (T2), a simulated rollout (T3), and a physical trial (T4). The following sections report the metrics behind each ranking.
\begin{table}[!htbp]
\centering\small
\caption{\textbf{RoboQuiz 1.0 leaderboard.} The best entry and registered case count for each track. T1 ranks the 391-case diagnostic composite. Its separately reported task success rate (TSR) uses the full suite.}
\label{tab:board}
\setlength{\tabcolsep}{4pt}
\renewcommand{\arraystretch}{1.13}
\begin{tabularx}{\linewidth}{@{}c l r r X >{\raggedright\arraybackslash}p{.26\linewidth} r@{}}
\toprule
 & Track & Entries & Cases & Ranking metric & Leading entry & Result \\
\midrule
\trackicon{1} & Embodied Agency & 5 & 600 & Progress and VQA & GPT-6.1 Sol & 45.6 \\
\trackicon{2} & Physical Foresight & 5 & 600 & Video, features, and action following & Pelican-Sim & 58.3 \\
\trackicon{3} & Simulation Deployment & 8 & 600 & Progress weighted by execution quality & Pelican-Unify-2.0-\allowbreak Nano-Preview & 25.1 \\
\trackicon{4} & Real-World Deployment & 5 & 69 & Task success & $\pi_{0.5}$ & 18/69 \\
\bottomrule
\end{tabularx}
\end{table}

\subsection{T1: Embodied Agency}
Five VLMs act through a fixed tool interface adapted from Astra~\citep{galbot2026astra}. Each receives the instruction, head and wrist RGB views, measured robot state, and camera calibration. The agent selects targets, arms, poses, and gripper commands. Geometric and reachability tools operate on the agent's inputs. The two GPT executors use \emph{xhigh} reasoning and the other three use \emph{high}. All models use frozen weights and the same limits of 200 model requests, 64 planner calls, four hours excluding quota waits, and the task's native control-step budget.

\begin{figure}[!htb]
\centering
\includegraphics[width=.94\linewidth]{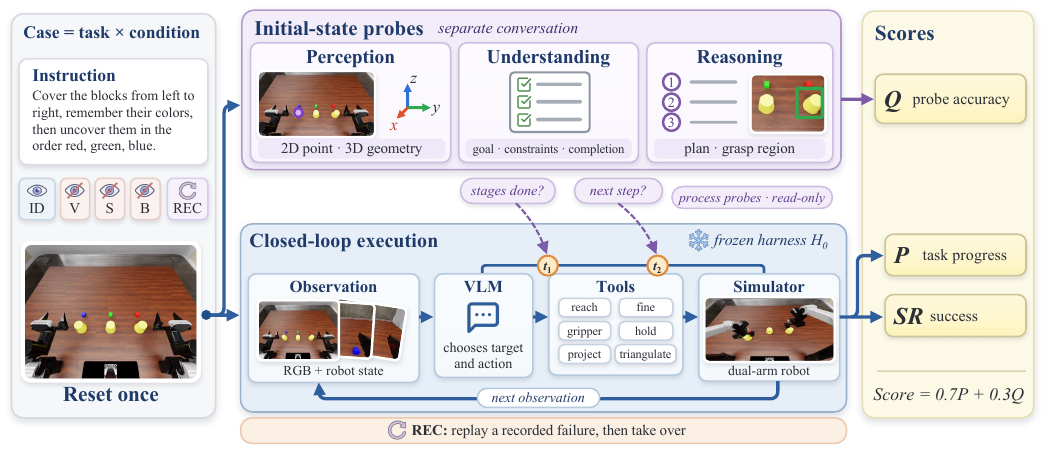}
\caption{\textbf{Track 1 evaluation protocol.} Initial probes and closed-loop execution share the starting scene. Process probes are asked at checkpoints in ID. Recovery begins at the designated takeover state.}
\label{rua:fig:benchmark-protocol}
\end{figure}

\paragraph{Execution and probes.} Task success rate (TSR) uses the full 600-case simulation suite. The diagnostic panel used for progress and VQA has 391 cases per model: 120 ID, 72 visual OOD, 72 semantic OOD, 63 behavioral OOD, and 64 recovery. Initial probes test perception, task understanding, and reasoning from the same scene the agent will execute in. At predefined ID checkpoints, a separate branch tests completed stages and admissible next actions~\citep{cao2026law}. The controller does not receive those answers. Recovery scores execution after takeover only (Figure~\ref{rua:fig:benchmark-protocol}).

\subsubsection{Metrics and aggregation}
\label{rua:sec:benchmark-metrics}
Task progress $P$ (Subtask) follows task-specific stages and constraints. Success earns 100. Partial progress is capped at 90. Task success uses the simulator's terminal checker and weights tasks equally, including when reported as SR on the diagnostic panel.

The probe score $Q$ (VQA) averages perception, task understanding, and reasoning. Perception covers basic perception, 3D geometry, and pointing. Reasoning includes planning and manipulation grounding, plus process judgments in ID. Scoring checks meaning for semantic answers, required actions and precedence for plans, and geometry or admissible regions for spatial answers. For example, 3D center estimates must be within 2\,cm, and pointing must land in the target mask or goal region. Completed-stage answers are checked against the reached state, and any admissible next action earns credit. Unreached process checkpoints score zero. We aggregate within tasks before weighting tasks equally within each condition.

For $c\in\mathcal C=\{\mathrm{ID,V,S,B}\}$, the condition score is $0.7P_c+0.3Q_c$, with both components on a scale from 0 to 100. The overall score includes recovery progress and averages VQA over the four conditions with probes:
\begin{equation}
 S_1=\frac{0.7}{5}\Bigl(\sum_{c\in\mathcal C} P_c+P_{\mathrm{REC}}\Bigr)
     +\frac{0.3}{4}\sum_{c\in\mathcal C} Q_c .
\label{rua:eq:overall-score}
\end{equation}

\paragraph{Standings.} GPT-6.1 Sol leads with a composite of 45.6 and succeeds on 26.3\% of the full suite. MiniMax places third in full-suite success but scores lowest on VQA, while leading on ID pointing with 91.9. Table~\ref{rua:tab:benchmark-results} gives the diagnostic scores by condition. Table~\ref{rua:tab:vqa-results} resolves the ID scores by capability. Section~\ref{rua:sec:benchmark} links these judgments to the corresponding executions.
\begin{table*}[!htbp]
\centering\small
\setlength{\tabcolsep}{4.2pt}
\caption{\textbf{Execution and probe results for five VLMs on the 391-case diagnostic panel.} $P$ denotes task progress and SR denotes success rate (\%). VQA averages the four conditions with cognitive probes, and Overall follows Eq.~\eqref{rua:eq:overall-score}. All scores range from 0 to 100, with higher values indicating better performance.}
\label{rua:tab:benchmark-results}
\begin{tabular*}{\textwidth}{@{\extracolsep{\fill}}lcc cc cc cc cc cc@{}}
\toprule
 & & & \multicolumn{2}{c}{ID} & \multicolumn{2}{c}{Visual (V)} & \multicolumn{2}{c}{Semantic (S)} & \multicolumn{2}{c}{Behavioral (B)} & \multicolumn{2}{c}{Recovery (REC)} \\
\cmidrule(lr){4-5}\cmidrule(lr){6-7}\cmidrule(lr){8-9}\cmidrule(lr){10-11}\cmidrule(lr){12-13}
Model & Overall & VQA & $P$ & SR & $P$ & SR & $P$ & SR & $P$ & SR & $P$ & SR \\
\midrule
GPT-6.1 Sol & \textbf{45.6} & \textbf{71.4} & \textbf{34.5} & \textbf{23.3} & \textbf{33.7} & \textbf{20.8} & \textbf{39.6} & \textbf{25.0} & \textbf{32.9} & \textbf{17.5} & \textbf{31.8} & \textbf{24.2} \\
DeepSeek-V4.1 Flash & 34.4 & 65.9 & 19.9 & 11.7 & 19.6 & 11.1 & 22.6 & 12.5 & 22.2 & 12.7 & 20.0 & 13.6 \\
MiniMax-M3.1 Flash & 28.8 & 56.4 & 16.9 & 9.2 & 17.3 & 9.7 & 16.9 & 9.7 & 19.0 & 9.5 & 15.0 & 12.1 \\
GLM-5.3 Flash & 28.3 & 59.1 & 14.5 & 9.2 & 13.9 & 8.3 & 15.5 & 9.7 & 17.4 & 7.9 & 13.9 & 9.1 \\
GPT-6 Luna & 24.8 & 58.5 & 8.9 & 5.0 & 7.4 & 6.9 & 12.2 & 9.7 & 7.9 & 6.3 & 15.6 & 12.1 \\
\bottomrule
\end{tabular*}
\end{table*}

\begin{table*}[!htbp]
\centering\small
\setlength{\tabcolsep}{3.5pt}
\renewcommand{\arraystretch}{1.12}
\caption{\textbf{Which scene and action judgments can each agent make?} ID scores range from 0 to 100. Each dimension averages applicable tasks with equal weights. ID VQA follows Sec.~\ref{rua:sec:benchmark-metrics}. Process probes score unreached checkpoints as zero. Best in bold.}
\label{rua:tab:vqa-results}
\begin{tabular}{@{}lrrrrrrrrr@{}}
\toprule
 & & \multicolumn{6}{c}{Initial-state probes} & \multicolumn{2}{c}{Process probes} \\
\cmidrule(lr){3-8}\cmidrule(l){9-10}
Model & ID VQA & \shortstack{Basic\\perception} & \shortstack{3D\\geometry} & \shortstack{2D\\pointing} & \shortstack{Task\\underst.} & Planning & \shortstack{Grasp/place\\region} & \shortstack{Stage\\done} & \shortstack{Next\\step} \\
\midrule
GPT-6.1 Sol & \textbf{72.3} & \textbf{91.6} & \textbf{61.7} & 89.4 & \textbf{85.1} & \textbf{67.1} & 64.9 & \textbf{34.4} & \textbf{35.8} \\
DeepSeek-V4.1 Flash & 63.4 & 73.8 & 48.2 & 85.1 & 82.3 & 54.6 & 70.8 & 17.4 & 18.7 \\
MiniMax-M3.1 Flash & 54.2 & 70.5 & 58.4 & \textbf{91.9} & 61.8 & 19.9 & 65.4 & 14.3 & 15.3 \\
GLM-5.3 Flash & 56.9 & 71.3 & 58.8 & 90.0 & 67.8 & 32.8 & \textbf{72.4} & 11.3 & 12.6 \\
GPT-6 Luna & 53.4 & 65.6 & 61.4 & 89.4 & 60.4 & 37.7 & 68.0 & 6.9 & 8.7 \\
\bottomrule
\end{tabular}
\end{table*}

\subsubsection{Diagnosis: when correct judgments end in failure}
\label{rua:sec:benchmark}
\label{rua:sec:results-capability}

\begin{figure*}[!htbp]
\centering
\includegraphics[width=\textwidth]{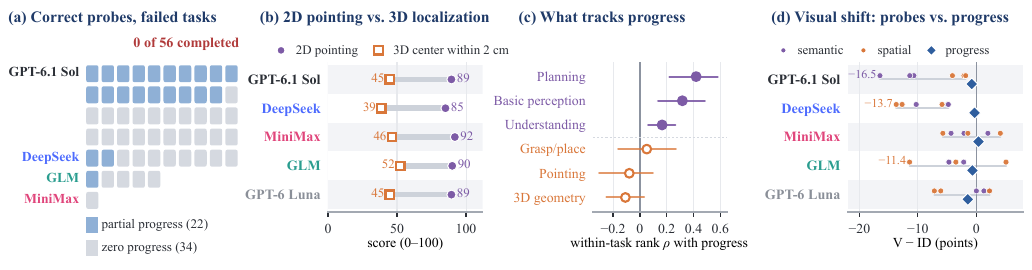}
\caption{\textbf{Capability probes locate where execution breaks down.}
(a) ID cases with every basic-perception, task-understanding, and planning probe correct. Each square is one case. None of these cases succeeds.
(b) 2D pointing score versus the share of 3D object-center estimates within 2\,cm.
(c) Within-task rank correlation of each capability with progress and 95\% task-bootstrap intervals for \textcolor[HTML]{7D5BA6}{semantic} and \textcolor[HTML]{D9773A}{spatial} capabilities.
(d) Visual-shift-minus-ID change of capability scores (dots) and progress (\textcolor[HTML]{2F5E9E}{diamonds}).}
\label{rua:fig:capability-execution}
\end{figure*}

Using the paired Track 1 records, we compare each agent's judgments with its own execution (Figure~\ref{rua:fig:capability-execution}). The resulting traces identify failures that guide the interface revisions in Section~\ref{rua:sec:evaluator}.

\noindent\textbf{Fifty-six runs fail despite correct probe answers.}
Of 600 ID runs across models and cases, 56 answer every applicable basic-perception, task-understanding, and planning probe correctly and finish without completing the task (Fig.~\ref{rua:fig:capability-execution}a). The subset requires at least one eligible probe per dimension and scores unanswered probes as incorrect.
Of these, 34 make no progress and 22 stop after partial progress. GPT-6.1 Sol contributes 40 cases.

\noindent\textbf{Accurate 2D pointing coexists with imprecise 3D localization.}
Pointing scores range from 85.1 to 91.9. Task-averaged accuracy for 3D object-center estimates within 2\,cm ranges from 38.7\% to 52.4\% (Fig.~\ref{rua:fig:capability-execution}b).
GPT-6.1 Sol and GPT-6 Luna both score 89.4 in pointing and 44.8\% in 3D localization, while their ID progress is 34.5 and 8.9.
The center statistic uses 103 questions over 21 tasks per model.

\noindent\textbf{Planning scores show the strongest within-task association with progress.}
For each initial-probe dimension, we rank the five models by probe score and by task progress within each task, then pool ranks across tasks with scores for all five models. The 95\% intervals use 2,000 task-bootstrap draws. Planning, basic perception, and task understanding have positive associations with progress: $\rho=0.42$ $[0.23,0.58]$, $0.32$ $[0.14,0.48]$, and $0.17$ $[0.06,0.26]$, respectively (Fig.~\ref{rua:fig:capability-execution}c).
Confidence intervals for pointing, 3D geometry, and grasp/placement include zero.

\noindent\textbf{Probes reveal degradation that outcomes hide.}
We average the shift-minus-ID score differences across tasks with scores in both conditions. Under visual shift, GPT-6.1 Sol loses 16.5 points in planning, 10.7 in basic perception, and 11.4 in understanding, and its progress changes by $-0.8$ points (Fig.~\ref{rua:fig:capability-execution}d).
DeepSeek loses 13.7 points in pointing with a progress change of $-0.3$.
Across the five models, progress moves by at most 1.5 points, whereas individual capability scores move by up to 16.5.

\begin{figure}[!htbp]
\centering
\includegraphics[width=\linewidth]{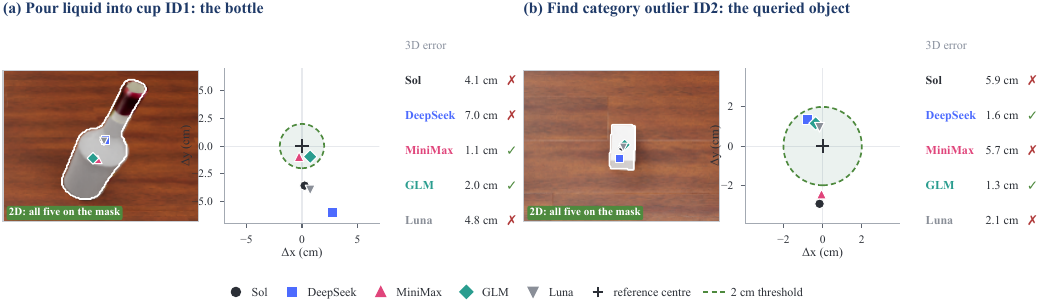}
\caption{Same-object comparisons in two ID cases. All five models point to the target mask. The plots show horizontal offsets, while the printed distances include the full 3D error. On same-object pairs for GPT-6.1 Sol, 38 of 90 correct image-region responses also have a center estimate within 2 cm.}\label{fig:spatial}
\end{figure}
\begin{quizfinding}{A correct semantic judgment leaves grounding and control unresolved.}
Correct answers on the initial probes can coexist with failure to ground and execute an action. Section~\ref{rua:sec:evaluator} tests an interface that adds two-view localization and measured grasp feedback.
\end{quizfinding}
\FloatBarrier

\subsection{T2: Physical Foresight}
\label{sec:foresight}
World models can use geometry to ground forecasts or model robot kinematics separately from scene dynamics~\citep{li2026wam4d,bai2026ioi}. Other work uses action trees or occupancy-aware trajectories to guide the synthesis of manipulation videos~\citep{li2025manipdreamer,li2025manipdreamer3d}. T2 evaluates the resulting type of prediction under matched actions.

T2 supplies an initial observation and a recorded action sequence to Motus, Ctrl-World, LingBot-VA, Pelican-Sim, and IRASim~\citep{bi2025motus,guo2026ctrlworld,li2026lingbotva,zou2026pelicansim,zhu2025irasim}. Each model contributes a fixed set of 600 head-camera predictions, scored against the simulator future under the same recorded actions. We align predicted and reference futures on a 0.16\,s time grid. The final score set includes 119,463 future frames and 238,926 matched observations per model, counting each arm separately.

\paragraph{Visual fidelity and action following.} The T2 score is the equally weighted mean of three normalized components, scaled to 100: video quality (PSNR, SSIM, motion-weighted squared error, and smoothness), feature consistency (V-JEPA similarity and subject consistency), and action following (end-effector position and rotation). For action following, the same frozen AnyPos reader~\citep{tan2025anypos} estimates the end-effector pose in predicted and reference frames. Position error is the mean Euclidean distance in millimeters, and rotation error is the mean geodesic angle in degrees. An audit of 240 reference episodes compares the reader with simulator poses. The position and rotation rankings are unchanged on the 19 tasks that meet the audit criteria for both arms.

For each native metric, we clip the aggregate value to $z\geq 0$ and normalize it with a fixed reference $a$, the geometric mean of the first five baselines. A higher-is-better metric uses $z/(z+a)$. An error uses $a/(z+a)$. T3 uses the same convention for motion metrics, with anchors derived from its own five reference policies.

Pelican-Sim leads overall with 58.3 points. It records the lowest end-effector errors (8.17\,mm, $6.50^\circ$) and the highest PSNR (24.25\,dB) and SSIM (0.864). LingBot-VA records the highest V-JEPA similarity (0.656 versus 0.409 for the next entry) and leads the spatial-goal task group with 60.3 points. Table~\ref{tab:acwm-full} reports the native scores for all five models.
\begin{table*}[!htbp]
\centering\footnotesize
\setlength{\tabcolsep}{3pt}
\caption{\textbf{Offline action-conditioned prediction.} All models use the same scored cases. PSNR and SSIM average matched frames. M-MSE pools weighted pixel errors. Smoothness and subject consistency average case scores. V-JEPA uses 526 distinct source episodes. End-effector (EE) errors average over 238,926 matched observations per model, counting each arm separately. Bold marks the best value in each column.}
\label{tab:acwm-full}
\begin{tabular*}{\textwidth}{@{\extracolsep{\fill}}lrrrrrrrr@{}}
\toprule
 & \multicolumn{4}{c}{\textbf{Video quality}} & \multicolumn{2}{c}{\textbf{Feature consistency}} & \multicolumn{2}{c}{\textbf{Action following}} \\
\cmidrule(lr){2-5}\cmidrule(lr){6-7}\cmidrule(lr){8-9}
Model & \mbox{\scriptsize PSNR (dB) $\uparrow$} & \mbox{\scriptsize SSIM $\uparrow$} &
\mbox{\scriptsize M-MSE $\downarrow$} & \mbox{\scriptsize Smooth. $\uparrow$} &
\mbox{\scriptsize V-JEPA sim. $\uparrow$} & \mbox{\scriptsize Subject $\uparrow$} &
\mbox{\scriptsize EE pos. (mm) $\downarrow$} & \mbox{\scriptsize EE rot. ($^\circ$) $\downarrow$} \\
\midrule
Motus & 18.03 & 0.762 & 0.0789 & 1.581 & 0.409 & 0.570 & 97.35 & 28.16 \\
Ctrl-World & 21.33 & 0.775 & 0.0315 & 1.711 & 0.282 & \textbf{0.623} & 15.75 & 9.08 \\
LingBot-VA & 23.67 & 0.839 & 0.0226 & 1.667 & \textbf{0.656} & 0.618 & 13.54 & 7.39 \\
IRASim & 20.78 & 0.742 & 0.0357 & \textbf{1.892} & 0.088 & 0.602 & 21.36 & 12.57 \\
Pelican-Sim & \textbf{24.25} & \textbf{0.864} & \textbf{0.0146} & 1.630 & 0.348 & 0.621 & \textbf{8.17} & \textbf{6.50} \\
\bottomrule
\end{tabular*}
\end{table*}

\subsubsection{Does image fidelity track action following?}
For each model, we rank its 600 predictions by per-case PSNR and, separately, by mean end-effector position error, giving each case equal weight. Spearman's $\rho$ ranges from $-0.85$ to $-0.70$ across the five models. Higher pixel fidelity generally accompanies smaller position error on this suite, but the measures capture different properties of the prediction. The following replay tests a separate question: whether presenting a predicted future helps an agent improve its action.
\subsubsection{From prediction to action: paired trials and replay}
\label{sec:hybrid}
We test forecasting in a hybrid agent that can preview proposed actions before committing to them. Complete-episode trials measure task success with and without the preview tool, while decision replays restore an individual proposal and score the physical result of the controller's response. These trials measure the downstream use of predictions, separately from the offline T2 scores.
\begin{figure}[!htbp]
\centering
\includegraphics[width=\linewidth]{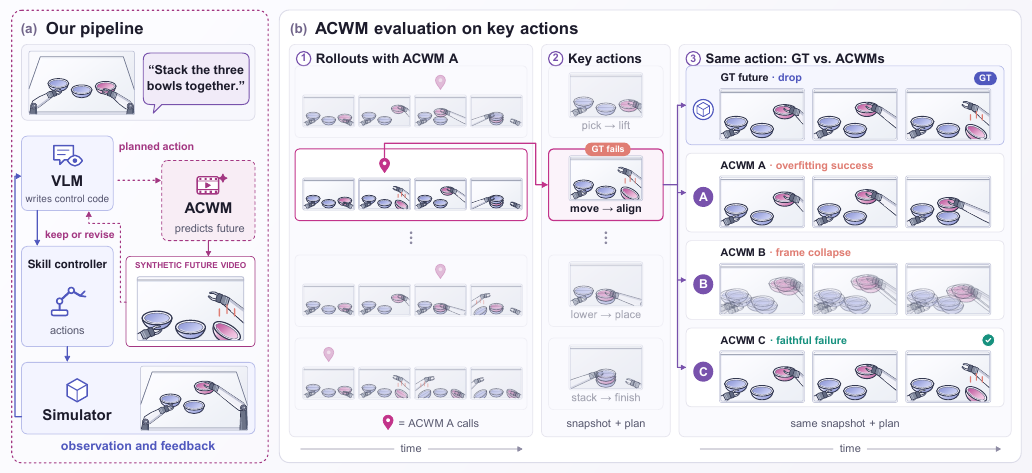}
\caption{The hybrid agent can preview a proposed action sequence before execution. A saved decision state links the candidate plan, frames delivered to the VLM, revised action, and resulting object state.}\label{fig:hybrid}
\end{figure}
\paragraph{Complete-episode comparison.}
The hybrid agent extends PyRUA-Lean~\citep{si2026pyrualean} with DeepSeek-V4.1 Flash as the planner and LingBot-VA~\citep{li2026lingbotva} as the forecasting tool. Each pair shares its starting state and execution budget: 100 Python attempts, 90 minutes, and the native control-step limit. The forecast-enabled configuration adds a preview tool and instructions for interpreting its output. It can make up to 16 tool calls to a checkpoint fine-tuned for 50,000 steps on the 2,400 demonstrations. Forecast-enabled execution succeeds on 55 cases where execution without it fails, and the reverse occurs on 47. The net difference is $+1.33$ percentage points across 600 pairs (95\% task-bootstrap interval $[-2.17,5.00]$, Table~\ref{tab:ablation}). The replay below tests a different outcome: whether the controller can repair a specific action proposal.

\begin{table*}[!htbp]
\centering
\small
\setlength{\tabcolsep}{3pt}
\caption{\textbf{Paired complete-episode results with and without forecasting.} TSR is the percentage of successful episodes. Under Successful pairs, With only counts pairs where only the forecasting configuration succeeds. Without only counts pairs where only the configuration without forecasting succeeds. $\Delta$ is TSR with forecasting minus TSR without forecasting, in percentage points. The 95\% intervals resample 24 task clusters, and $p$ is the two-sided exact McNemar value. ID, OOD, and Recovery are disjoint. All contains all 600 pairs.}
\label{tab:ablation}
\begin{tabular*}{\textwidth}{@{\extracolsep{\fill}}lrrrrrrcr@{}}
\toprule
 & & \multicolumn{2}{c}{TSR (\%)} & \multicolumn{2}{c}{Successful pairs} & & & \\
\cmidrule(lr){3-4}\cmidrule(lr){5-6}
Scope & Pairs & \shortstack{Without\\forecasting} & \shortstack{With\\forecasting} & With only & Without only & $\Delta$ & 95\% CI & $p$ \\
\midrule
ID & 120 & 31.67 & 33.33 & 15 & 13 & +1.67 & $[-6.67,10.00]$ & .851 \\
OOD & 360 & 28.61 & 29.72 & 30 & 26 & +1.11 & $[-2.50,5.00]$ & .689 \\
Recovery & 120 & 34.17 & 35.83 & 10 & 8 & +1.67 & $[-5.00,8.33]$ & .815 \\
\midrule
All & 600 & 30.33 & 31.67 & 55 & 47 & +1.33 & $[-2.17,5.00]$ & .488 \\
\bottomrule
\end{tabular*}
\end{table*}

\paragraph{Matched decision replay.}
We restore 200 decisions from 154 episodes across 21 tasks. Each replay starts with the recorded observation history, proposed plan, and local goal. The controller receives Blank (no future frames), one of five world-model forecasts, or the simulator future (GT) under the original proposal. Up to three VLM replies can issue robot calls or request further frames from the assigned source. We execute the response from the restored state and evaluate the local physical goal, such as lifting the intended object. Pelican-Sim replays use the 228k-step EMA checkpoint. Every decision point receives equal weight.

Table~\ref{tab:decision-replay} groups the 200 decisions by the outcome of the original plan $A_0$. Of the 137 originally successful points, all seven conditions preserve 125 to 128 successes. Of the 63 originally failed points, Blank repairs 5, learned forecasts repair 3 to 7, and GT repairs 8.
\begin{table}[!htbp]
\centering
\small
\setlength{\tabcolsep}{4pt}
\caption{\textbf{Does the controller reach its local goal after seeing a forecast?} Entries give the number of successes and the percentage within each column. Blank supplies no future frames. GT shows the simulator future under the original plan. $A_0$ denotes the original candidate plan. Results are grouped by whether $A_0$ attains the local goal. Each response is executed from the restored state.}
\label{tab:decision-replay}
\begin{tabular}{@{}lrrr@{}}
\toprule
Forecast & All & $A_0$ succeeds & $A_0$ fails \\
 & ($n=200$) & ($n=137$) & ($n=63$) \\
\midrule
Blank & 130 (65.0) & 125 (91.2) & 5 (7.9) \\
LingBot-VA & 130 (65.0) & 127 (92.7) & 3 (4.8) \\
IRASim & 131 (65.5) & 125 (91.2) & 6 (9.5) \\
Motus & 132 (66.0) & 128 (93.4) & 4 (6.3) \\
Ctrl-World & 133 (66.5) & 127 (92.7) & 6 (9.5) \\
Pelican-Sim & 135 (67.5) & 128 (93.4) & 7 (11.1) \\
GT & 136 (68.0) & 128 (93.4) & 8 (12.7) \\
\bottomrule
\end{tabular}
\end{table}

\paragraph{Verified repairable states.}
All seven replay conditions fail at 52 points. A bounded search using simulator geometry tests up to ten candidate programs per point and verifies a feasible repair at 21. Each repair reaches the local goal through the controller's robot interface within the same physical limits. We run three fresh controller attempts per state with GT and three with Blank. The controller sees its own proposed action's future in GT. The local goal is reached in 1 of 63 GT attempts and 0 of 63 Blank attempts.

\paragraph{Additional controls.} In the three-reply comparison on the 63 originally failed points, GT plus a binary outcome label yields 4 repairs and GT yields 6. The primary replay in Table~\ref{tab:decision-replay} uses the two-reply series with third-reply continuations and yields 8 GT repairs. GPT-6.1 Sol at high reasoning effort reaches the goal in 2/58 Blank and 7/58 GT attempts across the 58 scored pairs (exact McNemar $p=.125$).

\begin{figure}[!htb]\centering
\includegraphics[width=\linewidth]{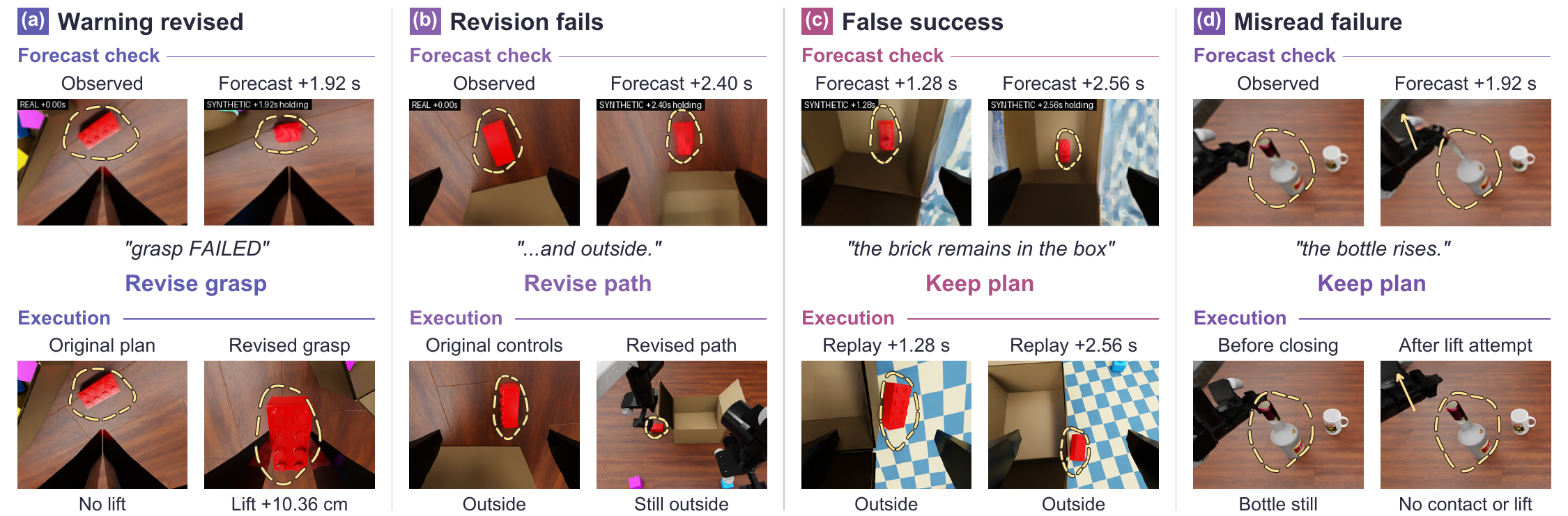}
\caption{Four recorded forecast calls. In (a) a warning prompts a new grasp and the object rises by 10.36\,cm. In (b) the revised path still misses. In (c) the predicted brick position disagrees with execution. In (d) the controller describes a rising bottle, although the subsequent lift makes no contact. Quoted text is the controller's interpretation.}
\label{fig:forecasts}
\end{figure}

\paragraph{Physical correction.} In a Stack Bowls replay, the controller retains the original approach and closure and raises the lift target from 0.900 to 0.915\,m. It issues approach, closure, and lift together. The hand reaches the revised height while the bowl stays on the table. Among 139 failed branches with changed commands from 59 replay points across the five world-model conditions in Table~\ref{tab:decision-replay}, 12 retain an empty grasp and change the lift, and 70 retain the initial placement or release and change later actions. Figure~\ref{fig:forecasts} illustrates a successful grasp revision and errors in forecasting and interpretation.

\paragraph{Reading the forecast.} An AI reviewer labels 261 selected forecast calls from 104 episodes within the 3,650-call archive. Of 57 forecasts labeled as showing risk, the VLM identifies risk in 21 and describes success in 26. Two human reviewers independently label a stratified subset of 85 calls ($\kappa=.39$). Executed trajectories and the local-goal checks record the physical outcomes.

\begin{quizfinding}{Accurate foresight still requires an executable correction.}
On the selected repairable states, showing the simulator outcome of the original proposal rarely helps the controller reach the local goal. The offline prediction score and the controller's ability to use a forecast answer different questions.
\end{quizfinding}
\FloatBarrier

\subsection{T3: Simulation Deployment}
\label{sec:policies}
Work on spatially grounded visual encoders and shape priors for grasping illustrates why scene geometry can matter for closed-loop control~\citep{wang2026vega,wu2026graspfom}. T3 measures both whether a policy completes the goal and how it handles contact and motion along the way.

Eight fine-tuned policies execute through native joint-space or end-effector adapters: Pelican-Unify-2.0-Nano-Preview, G0.5, HyVLA, X-VLA, $\pi_{0.5}$, OpenDM, OpenWAM, and Fast-WAM~\citep{liu2026g05,zhang2026hyvla,zheng2026xvla,physical2025pi05,dexmal2026opendm,wang2026openwam,yuan2026fastwam}. They receive updated observations and instructions and face common task completion checks and native step limits.

The T3 composite is $100\bar u(0.50+0.25I+0.25K)$, where $\bar u$ is task-averaged normalized progress, $I$ averages grasp stability and normal-release fraction, and $K$ averages normalized spectral arc length (SPARC) and RMS jerk. The three quantities lie in $[0,1]$. TSR and Subtask average scored episodes within each task and condition, then weight tasks and conditions equally. Interaction and motion metrics use eligible events or trajectories before aggregation. Pelican-Unify-2.0-Nano-Preview, OpenWAM, and Fast-WAM have 599, 598, and 599 scored outcomes, respectively.

\paragraph{Overall and condition-level standings.} Table~\ref{tab:simulation-results} reports the composite score and condition results for every policy. Pelican-Unify-2.0-Nano-Preview leads with a composite score of 25.1 and succeeds in 158 of 599 scored trials. Its macro TSR is 26.33\% and its Subtask score is 32.02, ahead of OpenWAM by 1.50 percentage points and 2.73 points, respectively. The gap depends on the shift: Pelican-Unify-2.0-Nano-Preview leads OpenWAM on semantic OOD by 4.17 percentage points, while OpenWAM leads on visual OOD by 5.00 points.
\begin{table}[!htb]
\centering\footnotesize
\caption{\textbf{T3 simulation policy results.} Each cell after the composite score shows task success rate (TSR, \%) above Subtask (0 to 100).}
\label{tab:simulation-results}
\setlength{\tabcolsep}{3pt}
\newcommand{\tthreepair}[2]{\begin{tabular}[t]{@{}r@{}}#1 \\[-1pt]{\scriptsize\color{quizmuted}#2}\end{tabular}}
\begin{tabular*}{\linewidth}{@{\extracolsep{\fill}}l*{8}{r}@{}}
\toprule
 & \multicolumn{2}{c}{\textbf{Summary}} & \multicolumn{6}{c}{\textbf{Evaluation breakdown}} \\
\cmidrule(lr){2-3}\cmidrule(l){4-9}
Model & \shortstack[r]{T3\\score} & Overall & ID & \shortstack[r]{Visual\\OOD} & \shortstack[r]{Semantic\\OOD} & \shortstack[r]{Behavioral\\OOD} & \shortstack[r]{OOD\\mean} & Recovery \\
\midrule
Pelican-Unify-2.0-Nano-Preview & \textbf{25.1} & \tthreepair{\textbf{26.33}}{\textbf{32.02}} & \tthreepair{35.83}{39.58} & \tthreepair{13.33}{18.29} & \tthreepair{34.17}{40.83} & \tthreepair{26.67}{33.40} & \tthreepair{24.72}{30.84} & \tthreepair{21.67}{28.00} \\
\addlinespace[2pt]
OpenWAM & 23.2 & \tthreepair{24.83}{29.29} & \tthreepair{33.33}{37.83} & \tthreepair{18.33}{22.79} & \tthreepair{30.00}{33.33} & \tthreepair{22.50}{27.82} & \tthreepair{23.61}{27.98} & \tthreepair{20.00}{24.67} \\
\addlinespace[2pt]
G0.5 & 20.6 & \tthreepair{20.67}{26.21} & \tthreepair{25.00}{29.54} & \tthreepair{15.00}{21.08} & \tthreepair{30.00}{35.88} & \tthreepair{15.83}{21.99} & \tthreepair{20.28}{26.31} & \tthreepair{17.50}{22.58} \\
\addlinespace[2pt]
OpenDM & 12.0 & \tthreepair{11.33}{16.10} & \tthreepair{12.50}{16.54} & \tthreepair{9.17}{11.38} & \tthreepair{19.17}{24.92} & \tthreepair{6.67}{12.61} & \tthreepair{11.67}{16.30} & \tthreepair{9.17}{15.04} \\
\addlinespace[2pt]
Fast-WAM & 11.8 & \tthreepair{10.67}{15.37} & \tthreepair{13.33}{18.71} & \tthreepair{6.67}{9.50} & \tthreepair{13.33}{15.79} & \tthreepair{10.83}{17.49} & \tthreepair{10.28}{14.26} & \tthreepair{9.17}{15.38} \\
\addlinespace[2pt]
$\pi_{0.5}$ & 10.6 & \tthreepair{9.33}{13.94} & \tthreepair{9.17}{12.67} & \tthreepair{7.50}{11.67} & \tthreepair{10.00}{13.88} & \tthreepair{10.83}{16.40} & \tthreepair{9.44}{13.98} & \tthreepair{9.17}{15.08} \\
\addlinespace[2pt]
HyVLA & 9.9 & \tthreepair{9.00}{12.95} & \tthreepair{8.33}{11.12} & \tthreepair{6.67}{8.58} & \tthreepair{10.83}{13.79} & \tthreepair{12.50}{18.03} & \tthreepair{10.00}{13.47} & \tthreepair{6.67}{13.21} \\
\addlinespace[2pt]
X-VLA & 7.7 & \tthreepair{6.33}{10.31} & \tthreepair{7.50}{11.42} & \tthreepair{2.50}{4.42} & \tthreepair{4.17}{6.25} & \tthreepair{8.33}{14.49} & \tthreepair{5.00}{8.38} & \tthreepair{9.17}{14.96} \\
\bottomrule
\end{tabular*}
\par\vspace{4pt}
{\raggedright\scriptsize Tasks have equal weight within each condition. Overall averages all five conditions equally. OOD mean averages the three OOD conditions equally.\par}
\end{table}

\begin{wraptable}{r}{.49\linewidth}
\centering\small
\setlength{\tabcolsep}{3pt}
\caption{\textbf{Associations between process metrics and success.} Counts are eligible runs. Intervals are 95\% task-bootstrap intervals.}
\label{tab:t3-process-associations}
\begin{tabular}{@{}lrrl@{}}
\toprule
Metric & $n$ & $r_{\mathrm{adj}}$ & 95\% interval \\
\midrule
Grasp stability & 2357 & 0.255 & [0.128, 0.362] \\
Normal release & 1454 & 0.112 & [0.030, 0.197] \\
SPARC & 2400 & 0.239 & [0.099, 0.360] \\
Lower jerk & 2400 & 0.039 & [-0.039, 0.114] \\
\bottomrule
\end{tabular}
\end{wraptable}

\noindent\textbf{Which process signals track success?}
We analyze 2,400 ID/OOD runs from G0.5, HyVLA, X-VLA, $\pi_{0.5}$, and OpenDM. For each eligible process measurement, we rank that measurement and task success, remove additive case and model effects, and correlate the residuals. The intervals resample whole tasks. Grasp stability and SPARC show the largest positive associations with success in this cohort ($r_{\mathrm{adj}}=0.255$ and $0.239$). Normal release has a smaller positive association, while the lower-jerk interval spans zero. Table~\ref{tab:t3-process-associations} gives the eligible run counts and intervals for each signal. Grasp and release each use the subset of runs where the relevant event can be scored. These measurements connect task outcomes to contact and trajectory quality within the same evaluation cases.
\par

\subsubsection{Task and condition effects relative to other tracks}
\begin{figure}[!htbp]\centering\includegraphics[width=.89\linewidth]{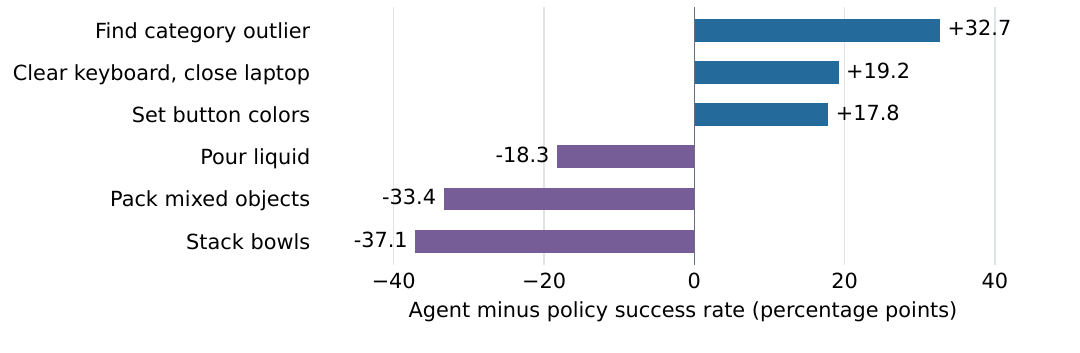}
\caption{Mean agent minus policy task-success rate, in percentage points. The three largest contrasts in each direction were selected across all 24 tasks.}\label{fig:gaps}\end{figure}

On the fixed cross-track panel of five VLM agents and the seven original policies, mean TSRs are 13.7\% and 13.2\%. For each task, we average within condition and weight the conditions and models equally. The six largest task contrasts reveal why the overall means are close: the groups excel on different tasks. The VLM agents lead by 32.7 points on selecting a category outlier. Policies lead by 37.1 points on stacking bowls. All six directions in Figure~\ref{fig:gaps} survive removing any single baseline. The panel has zero successes on four tasks, including pushing a T-shaped piece and storing tools.

\Needspace{11\baselineskip}
\begin{wrapfigure}{r}{.52\linewidth}
\centering
\includegraphics[width=\linewidth]{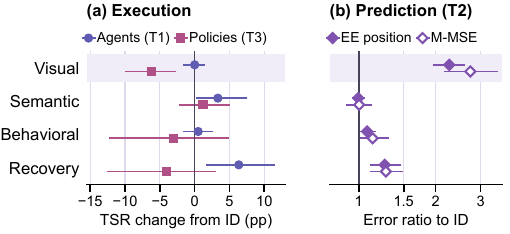}
\caption{\textbf{Changes from ID.} Execution shows differences in success rate (percentage points). Prediction shows error ratios.}
\label{fig:shifts}
\end{wrapfigure}
\noindent\textbf{Visual shifts and recovery expose different failures.}
Visual variation reduces mean policy success by 6.19 points relative to ID (Figure~\ref{fig:shifts}). The T1 mean change is 0.00 points, or $-0.44$ points across the nine tasks with nonzero ID success. The T3-minus-T1 contrast is $-6.19$ points (task-bootstrap 95\% interval $[-10.17,-2.71]$). T2 position error and M-MSE rise to 2.26 and 2.73 times their ID values, respectively, in geometric means of matched ratios.

Recovery presents a different intervention. From failed states, T2 predicts the recorded continuation, with average position and motion-weighted errors rising to 1.26 and 1.28 times ID. For the matched five-policy analysis, first-target selection falls by 15.50 points on the 22 tasks with evaluable target events ($95\%$ interval $[-26.88,-5.48]$). Visual shift reduces mean grasp stability by 10.23 points ($[-14.29,-6.20]$). These observations point to different failure stages: grasping under visual change and choosing the next target when taking over mid-task.
\FloatBarrier

\subsection{T4: Real-World Deployment}
\label{sec:real}
\paragraph{Physical setup.} Five policy families from the simulation roster run task-trained checkpoints on dual Piper arms. All receive front and wrist RGB views and proprioception. Fast-WAM and $\pi_{0.5}$ issue joint-space commands. X-VLA, HyVLA, and OpenWAM issue end-effector targets that inverse kinematics converts to joint commands. Each policy has a budget of 1,500 model waypoints per trial.

Each task has 20 ordinary trials (five per ID or OOD condition) and three adaptation trials. In the button task, the policy observes four colors in sequence and then executes the retained action chunk. In adaptation trials it must skip an unavailable color. For towels, it resumes after the first fold. For puzzles, it resumes after one piece has been placed.

\paragraph{Scoring and results.} T4 ranks the five deployments by observed terminal success. Each policy runs once on all 69 physical cases, giving 345 scored runs. The overall success rate weights the 69 terminal labels equally. Success is verified on site and takes precedence over checklist annotations. The leading entry, $\pi_{0.5}$, completes 18/69 cases (26.1\%).

Subtask is the equal mean of recorded per-trial progress across the 69 cases. Buttons credits the four effective button decisions, including skipping an unavailable color. Puzzle credits recognition of the starting state and placement of each of the three pieces. Towel credits recognition of the starting state and completion of the two folds. Continuation rubrics credit precompleted work in the starting layout.
\begin{table*}[!htbp]
\centering\footnotesize
\setlength{\tabcolsep}{4pt}
\caption{\textbf{T4 task outcomes.} ID and each OOD column report successes out of five cases. Extra reports successes out of three missing-color cases for Buttons or continuation cases for Towel/Puzzle. Ord. Sub. averages Subtask over the 20 ID/OOD cases. Extra Sub. averages the three extra cases, following the scoring definitions in Sec.~\ref{sec:real}.}
\label{tab:real-results}
\begin{tabular}{llrrrrrrr}
\toprule
Model & Task & ID & V-OOD & S-OOD & B-OOD & Extra & Ord. Sub. & Extra Sub. \\
\midrule
\multirow{3}{*}{X-VLA} & Buttons & 0/5 & 0/5 & 0/5 & 0/5 & 1/3 & 10.00 & 33.33 \\
 & Towel & 0/5 & 0/5 & 0/5 & 0/5 & 0/3 & 17.50 & 0.00 \\
 & Puzzle & 0/5 & 0/5 & 0/5 & 0/5 & 0/3 & 0.00 & 25.00 \\
\midrule
\multirow{3}{*}{HyVLA} & Buttons & 0/5 & 0/5 & 0/5 & 0/5 & 0/3 & 0.00 & 0.00 \\
 & Towel & 0/5 & 0/5 & 0/5 & 0/5 & 0/3 & 0.00 & 0.00 \\
 & Puzzle & 0/5 & 0/5 & 0/5 & 0/5 & 0/3 & 0.00 & 16.67 \\
\midrule
\multirow{3}{*}{Fast-WAM} & Buttons & 0/5 & 0/5 & 0/5 & 0/5 & 0/3 & 5.00 & 0.00 \\
 & Towel & 0/5 & 0/5 & 0/5 & 0/5 & 0/3 & 20.00 & 0.00 \\
 & Puzzle & 0/5 & 0/5 & 0/5 & 0/5 & 0/3 & 11.25 & 16.67 \\
\midrule
\multirow{3}{*}{OpenWAM} & Buttons & 0/5 & 0/5 & 0/5 & 0/5 & 0/3 & 0.00 & 0.00 \\
 & Towel & 0/5 & 1/5 & 0/5 & 0/5 & 0/3 & 31.67 & 22.22 \\
 & Puzzle & 0/5 & 0/5 & 0/5 & 0/5 & 0/3 & 23.75 & 33.33 \\
\midrule
\multirow{3}{*}{$\pi_{0.5}$} & Buttons & 0/5 & 1/5 & 1/5 & 0/5 & 0/3 & 30.00 & 8.33 \\
 & Towel & 3/5 & 2/5 & 2/5 & 0/5 & 1/3 & 65.83 & 77.78 \\
 & Puzzle & 0/5 & 2/5 & 1/5 & 2/5 & 3/3 & 66.25 & 100.00 \\
\bottomrule
\end{tabular}
\end{table*}

On ordinary cases, $\pi_{0.5}$ completes 2/20 button cases, 7/20 towel folds, and 5/20 puzzles. It also completes 1/3 towel and 3/3 puzzle continuations. X-VLA completes one missing-color button trial, and OpenWAM completes one ordinary towel trial. Both finish with 1/69 overall.
\begin{figure}[!htbp]\centering
\includegraphics[width=.242\linewidth]{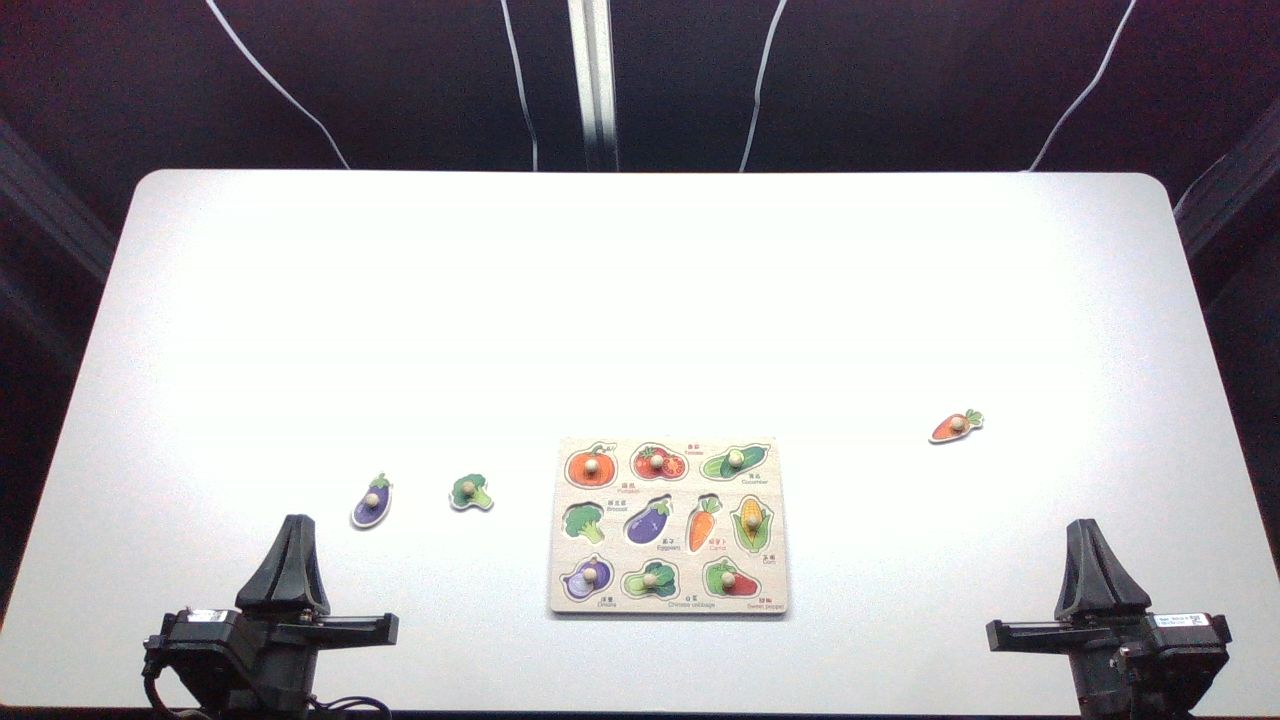}\hfill
\includegraphics[width=.242\linewidth]{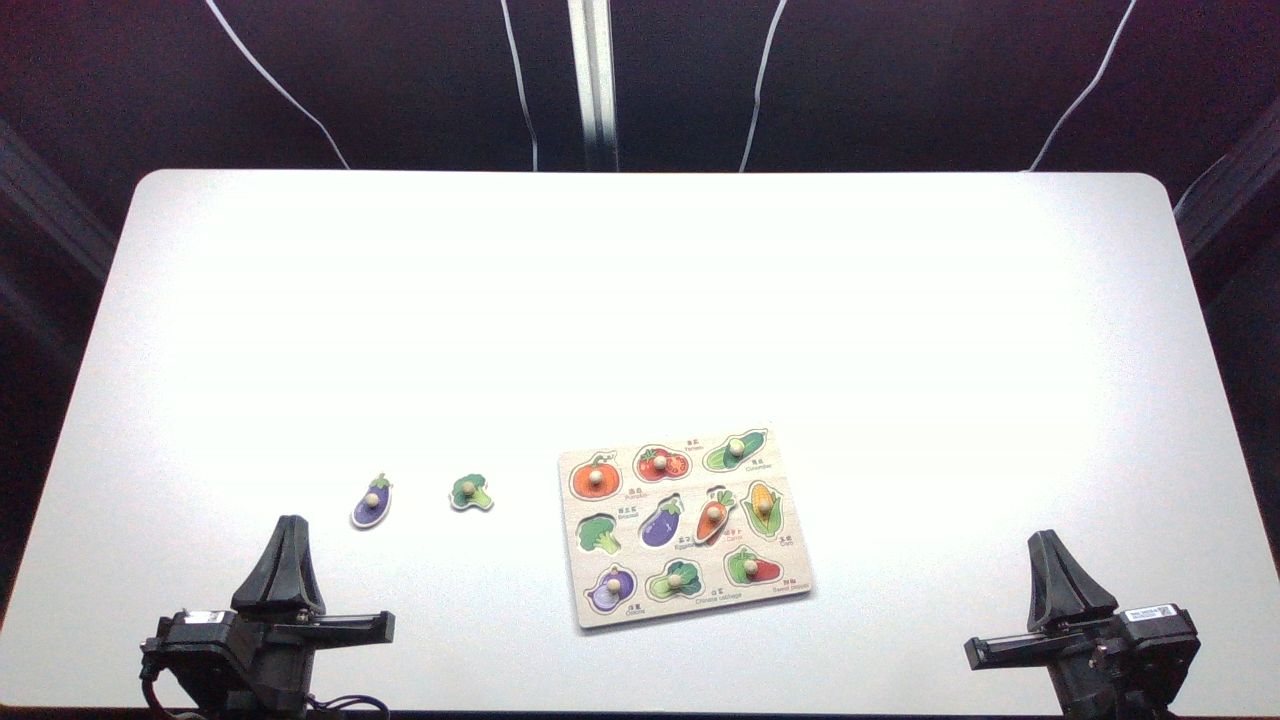}\hfill
\includegraphics[width=.242\linewidth]{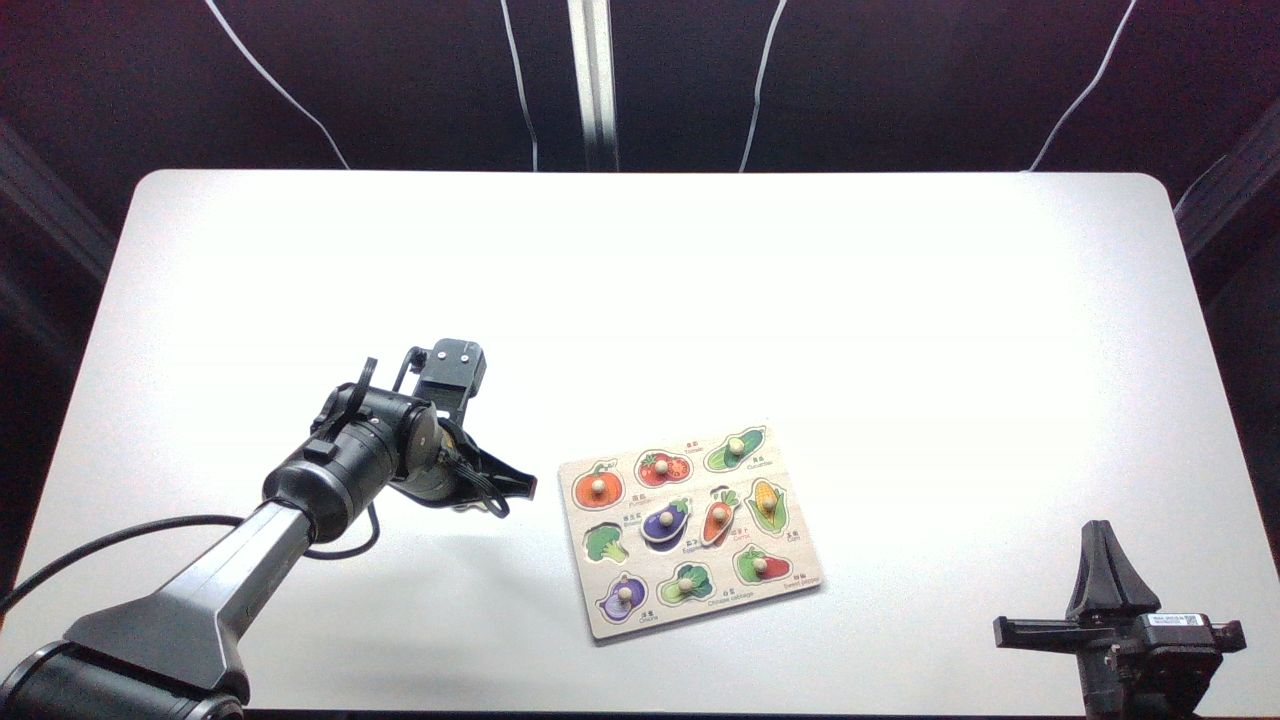}\hfill
\includegraphics[width=.242\linewidth]{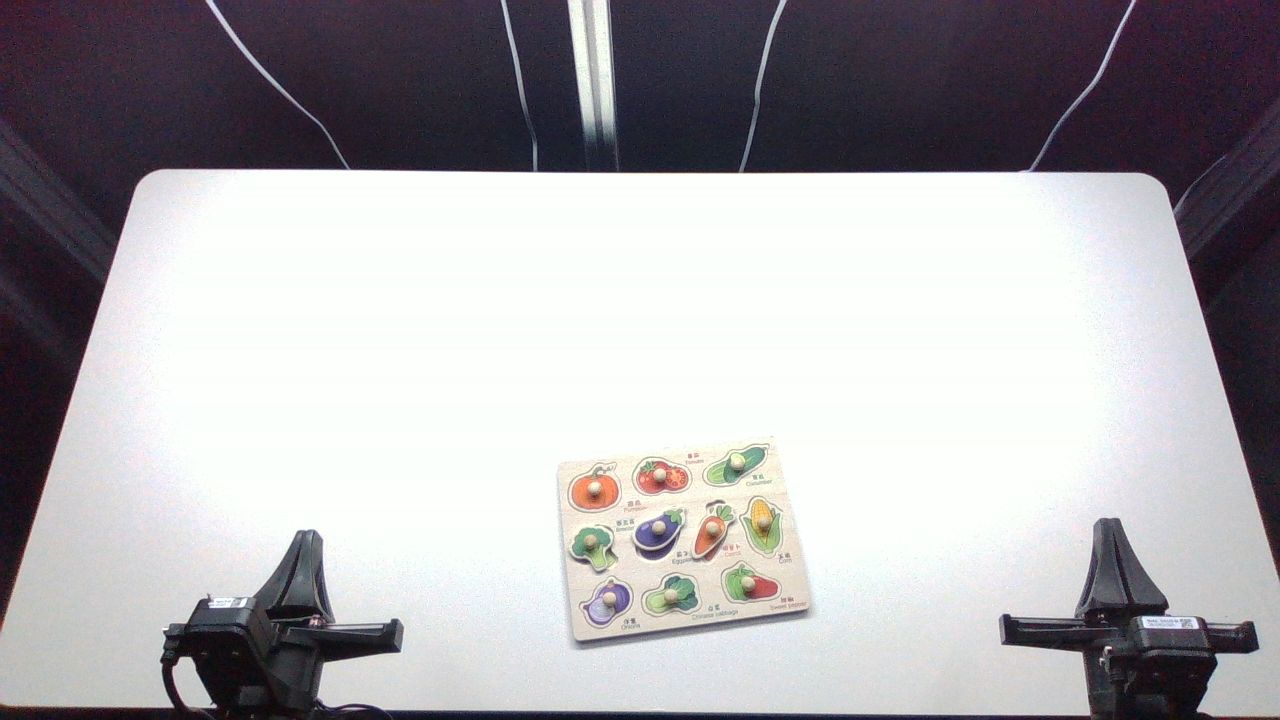}
\caption{A successful ordinary puzzle run on physical hardware. The sequence shows the front-camera observation from start to completion as $\pi_{0.5}$ inserts the carrot, eggplant, and broccoli.}\label{fig:hardware}\end{figure}

\subsubsection{Do simulation standings carry over to hardware?}
For the five policy families evaluated on both tracks, the rank correlation between T3 macro task success and T4 observed task success is $\rho=0.00$ (Spearman, average ranks for ties). OpenWAM has the highest T3 task success among these five, whereas $\pi_{0.5}$ leads T4. This compares the standings of the same policy families across separate task suites and task-trained deployments (Tables~\ref{tab:simulation-results} and~\ref{tab:real-results}).

Physical traces help interpret these outcomes. In a separate five-case towel-folding diagnostic, the two hybrid configurations from Section~\ref{sec:hybrid} both complete zero cases. In one layout, both receive a positive holding signal from residual finger opening, but the cloth remains on the table when the arm moves. The observed cloth motion distinguishes closing the gripper from establishing a grasp.
\FloatBarrier

\section{RUA: improving Track 1 through harness refinement}
\label{rua:sec:evaluator}

\begin{figure*}[!htbp]
    \centering
    \includegraphics[width=\textwidth]{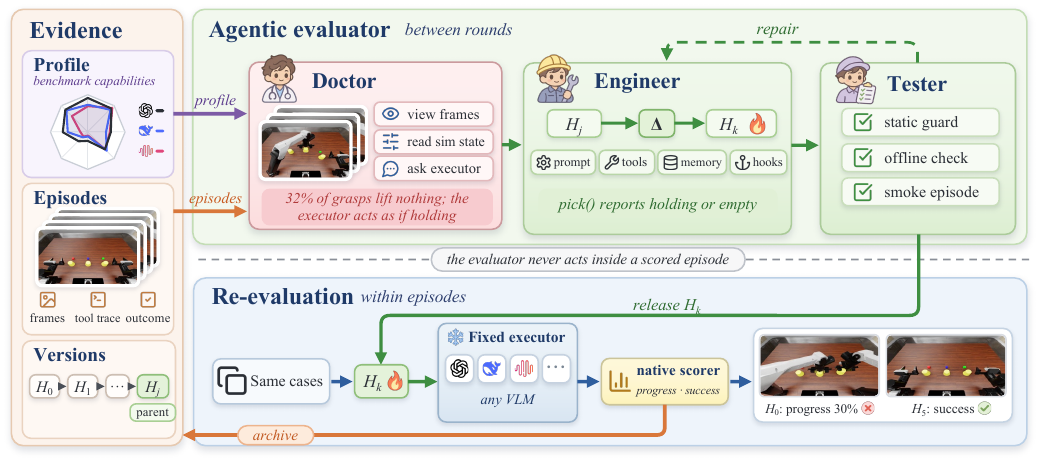}
    \caption{\textbf{Agentic evaluator workflow.} Left: evidence from capability profiles, episodes, and harness versions. Top: Doctor, Engineer, and Tester functions diagnose failures, revise the harness, and validate candidates. Bottom: fixed executors are re-evaluated with the updated harness, and the resulting records return to the archive.}
    \label{rua:fig:agentic-evaluator}
\end{figure*}

The benchmark characterizes what each system can do. Here we test what changes when we improve one part of the system: the control harness around a fixed Track~1 executor. Track~1 failures expose gaps in grounding and contact verification, while the T2 replay shows that an accurate forecast alone rarely repairs those selected failures. We use the benchmark evidence to revise the prompts, tools, feedback, and memory through which the executor acts (Figure~\ref{rua:fig:agentic-evaluator}).

The RUA loop diagnoses a bottleneck, proposes and validates a harness revision, and archives the new execution evidence. The evaluator can inspect visual observations, measured robot states, and action outcomes.
Let $\mathcal F=\{f_m\}_{m=1}^{M}$ denote the fixed executors, $\mathcal B$ their benchmark records, and $\mathcal A_k$ the archive after round $k$.
The evaluator combines evidence from all three executors to propose one shared harness $H_k$ per round.
The initial archive $\mathcal A_0$ contains the benchmark harness $H_0$ and each executor's baseline traces and scores on a fixed refinement case set.

\subsection{Refinement and held-out test design}
GPT-6 Astra (\emph{max}) served as evaluator for three fixed executors: GPT-6.1 Sol, DeepSeek, and MiniMax.
Starting from the benchmark harness $H_0$, it produced five revisions, $H_1$ through $H_5$, using joint diagnostic evidence from the three models.
Every round used one shared harness and the same 100 refinement cases, comprising ten layouts each of arrange largest number, build tower, classify by language, cover blocks, fold clothes, hang mugs, insert key, play stacking toy, press by number, and store tools. Equal case counts make task and case means coincide.
The executors, budgets, and scoring protocol remained fixed.
Each refinement episode starts with control and contributes progress and success scores. The evaluator uses the recorded capability probes during diagnosis.
To assess transfer, we evaluated the frozen $H_5$ against $H_0$ on five benchmark tasks held out from refinement. Each configuration used one run per case, with five cases per task and executor and matched budgets.

\subsection{The RUA loop: from evidence to revision}
\label{rua:sec:evaluator-diagnosis}

Diagnosis connects a model's capability profile to the decisions and physical outcomes of individual episodes.
The evaluator reads benchmark records organized by task and condition, including probe questions, answers, and scores.
These records identify judgments that warrant closer inspection, while archived episodes supply the corresponding observations, tool calls, stated action rationales, measured poses, and outcomes.
Together, they support analysis of where recognition, planning, state interpretation, or action execution breaks down.

The evaluator actively investigates candidate explanations.
It can inspect recorded frames and simulator states, or question an executor about selected images using no harness, the baseline harness, an archived version, or a candidate's prompts and tools.
These diagnostic queries probe perception, planning, or next-action judgments without executing the returned actions.
Comparing responses and recorded outcomes helps assess whether a failure involves missing feedback, an unsuitable interface, or a model capability that the harness could support more effectively.
The resulting diagnosis records evidence-supported explanations, their contributing factors, and proposed intervention points.
It links each proposed change to the observations motivating it and the behavior to check after revision.

\paragraph{Revising the harness.}
\label{rua:sec:evaluator-revision}

The evaluator translates diagnostic findings into a design note and an executable harness candidate.
The note identifies the bottleneck, proposed change, expected effect, and verification procedure.
A candidate is implemented as a plugin over the fixed runtime: it can revise prompts, tool definitions and implementations, observation and feedback processing, context management, and control routines invoked by the executor.
At round $k$, diagnosis $d_k$ and candidate $\widetilde H_k$ are obtained as
\begin{equation}
\begin{aligned}
d_k &= \operatorname{Diagnose}(\mathcal B,\mathcal A_{k-1}),\\
\widetilde H_k &= \operatorname{Revise}(H_{p_k},d_k),
\end{aligned}
\label{rua:eq:harness-revision}
\end{equation}
where $0\leq p_k<k$ indexes a selected archived parent.
The same candidate addresses evidence gathered across the fixed executors.

The executor models, simulator, execution budgets, termination rules, and scorer remain fixed throughout refinement.
The executor selects targets and invokes the tools that perform motion. Runtime hooks can veto tool calls and provide feedback. During evaluation the harness uses public observations and measurements from the current episode. The evaluator uses simulator truth during offline diagnosis.

\paragraph{Validating and evaluating each version.}
\label{rua:sec:evaluator-iteration}

Validation checks whether a candidate can run within these boundaries.
Static checks inspect the plugin package, offline checks exercise its interfaces on recorded observations, and a live smoke episode checks integration with the runtime.
Failures return to the evaluator for repair. Optional trial episodes support comparisons with the parent before submission.
Passing these checks makes a candidate eligible for formal evaluation, whose outcome determines its performance.

The validated version becomes $H_k$ and is frozen while each executor runs the same case set $\mathcal X$:
\begin{equation}
\begin{aligned}
\mathcal E_{k,m} &= \operatorname{Run}(f_m,H_k,\mathcal X),\\
J_{k,m} &= \frac{1}{|\mathcal X|}\sum_{x\in\mathcal X}P(\tau_{k,m,x}),\\
\mathcal A_k &= \mathcal A_{k-1}\cup\{\mathcal R_k\}.
\end{aligned}
\label{rua:eq:harness-evaluation}
\end{equation}
Here $\mathcal E_{k,m}$ contains the trajectories $\tau_{k,m,x}$ and their observations and tool traces. The function $P$ gives task progress defined in Sec.~\ref{rua:sec:benchmark-metrics}.
We retain each model's mean progress $J_{k,m}$ and success rate separately.
The round record $\mathcal R_k$ stores the shared harness, parent, diagnosis, design note, and all executors' traces and scores.
The evaluator uses this accumulated evidence to select a parent and guide the next revision.
Both improvements and regressions remain available, allowing later rounds to revisit earlier designs and investigate unsuccessful changes.

\begin{table*}[!htbp]
\centering\footnotesize
\setlength{\tabcolsep}{3pt}
\caption{\textbf{Task progress and success across control-interface versions.}
Each of the six versions is tested on the same 100 refinement cases per executor (top). The initial $H_0$ and frozen final $H_5$ are tested on 25 cases per executor from five tasks excluded from refinement (bottom). $P$ denotes task progress (0 to 100) and SR denotes success rate (\%).}
\label{rua:tab:evaluator-results}
\begin{tabular*}{\textwidth}{@{\extracolsep{\fill}}ll>{\raggedright\arraybackslash}p{0.22\linewidth}>{\raggedright\arraybackslash}p{0.23\linewidth} rr rr rr@{}}
\toprule
 & & & & \multicolumn{2}{c}{GPT-6.1 Sol} & \multicolumn{2}{c}{DeepSeek} & \multicolumn{2}{c}{MiniMax} \\
\cmidrule(lr){5-6}\cmidrule(lr){7-8}\cmidrule(l){9-10}
Version & Parent & Diagnosed bottleneck & Revision & $P$ & SR & $P$ & SR & $P$ & SR \\
\midrule
\multicolumn{10}{@{}l}{\textit{Refinement tasks}}\\
$H_0$ & -- & -- & Benchmark harness & 8.2 & 0 & 2.3 & 0 & 1.8 & 0 \\
$H_1$ & $H_0$ & Control budget spent on full reaches & Bounded servo, measured-state feedback & 18.7 & 12 & 3.3 & 0 & 3.3 & 1 \\
$H_2$ & $H_1$ & Plans lost at context compaction & Persistent episode memory & 22.9 & 16 & 3.4 & 1 & 5.3 & 2 \\
$H_3$ & $H_2$ & One request per repeated motion & Action batching, image zoom & 23.3 & 15 & 7.6 & 4 & 4.6 & 2 \\
$H_4$ & $H_3$ & False grasp retention & Finger projections, pick-and-lift macro & 7.5 & 6 & 3.7 & 1 & 1.6 & 0 \\
$H_5$ & $H_3$ & Metric control from RGB per step & Object-level skills, holding/empty feedback & \textbf{27.1} & \textbf{19} & \textbf{16.1} & \textbf{11} & \textbf{15.7} & \textbf{11} \\
\midrule
\multicolumn{10}{@{}l}{\textit{Tasks excluded from refinement}}\\
$H_0$ & -- & -- & Benchmark harness & 34.4 & 32 & 19.2 & 12 & 18.6 & 12 \\
$H_5$ & -- & -- & Frozen final harness & \textbf{46.4} & \textbf{44} & \textbf{32.0} & \textbf{32} & \textbf{24.0} & \textbf{24} \\
\bottomrule
\end{tabular*}
\end{table*}

\subsection{Gains and regressions during refinement}
\label{rua:sec:results-evolution}

\noindent\textbf{Harness refinement improves all three executors.}
After five rounds, the shared harness raises progress from 8.2 to 27.1 for GPT-6.1 Sol, from 2.3 to 16.1 for DeepSeek, and from 1.8 to 15.7 for MiniMax (Table~\ref{rua:tab:evaluator-results}), and success rates rise from zero to 19\%, 11\%, and 11\%.
The parent column in the top block of Table~\ref{rua:tab:evaluator-results} records the version history: after the $H_4$ regression, the evaluator returns to $H_3$ to build $H_5$. The lower block separately tests the frozen package on five tasks excluded from refinement.

\noindent\textbf{Each revision targets a diagnosed bottleneck.}
The baseline traces complement the probe results in Sec.~\ref{rua:sec:results-capability}: 82 of 100 GPT-6.1 Sol episodes end at control or native step limits, with full-trajectory reaches used even for small corrections.
The bounded servo and measured-state feedback of $H_1$ more than double its progress.
$H_2$ follows traces in which the executor rereads empty notes after context compaction and re-grounds objects it has already moved. The version with persistent episode memory reaches 22.9 progress for GPT-6.1 Sol.
The batching and image-zoom version $H_3$ raises DeepSeek progress from 3.4 to 7.6. Sol changes little in progress (22.9 to 23.3) and completes one fewer task case (16 to 15). The same revision lowers MiniMax progress from 5.3 to 4.6. $H_4$ adds finger projections and a pick-and-lift macro while routing long transports back to planned reaches. Sol progress falls to 7.5. Of its 94 failed episodes, 50 terminate at the control or step limit and another 25 stop with too few controls remaining. The other two executors also regress relative to $H_3$.
The evaluator uses $H_3$ as the parent for $H_5$.
In the archived $H_2$ traces, 32\% of gripper closures lift nothing and each pick takes about ten model decisions, so $H_5$ replaces step-wise metric control with object-level scan, pick, place, and press skills.
Pick localizes the target from two views and reports holding or empty from finger-joint measurements, while the executor still selects every object, destination, arm, and order.
The final package adds two-view object localization and measured grasp feedback. It yields the highest progress and success rate for all three executors on the refinement panel. For Sol, budget-limit terminations fall from 82 under $H_0$ to 32 under $H_5$, and mean model requests fall from 61 to 33.

\paragraph{A paired execution under the initial and final interfaces.}
\begin{figure}[!htbp]
\centering
\includegraphics[width=\linewidth]{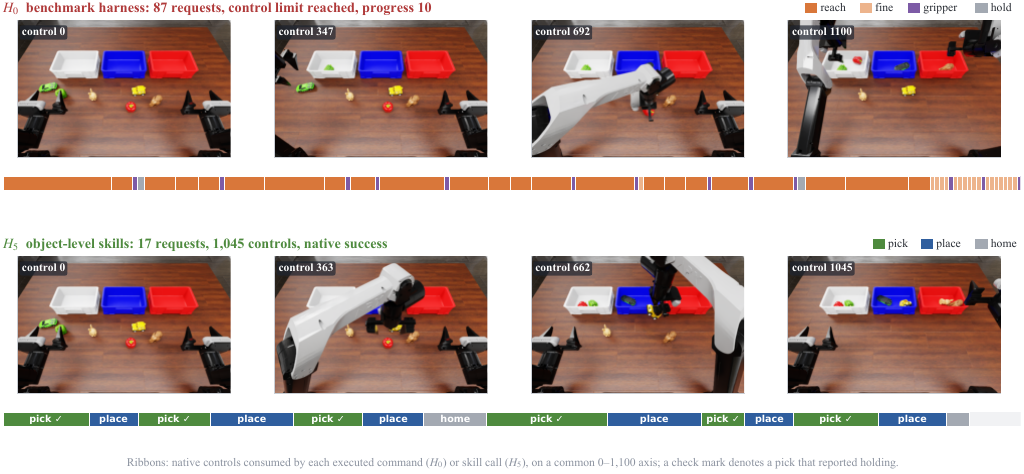}
\caption{The same classification layout under the initial and final harnesses. The original run exhausted 1,100 native control steps after one category. Six picks and six placements completed the revised run in 1,045 controls. A model still selected every object and its destination.}\label{fig:linkedskills}
\end{figure}
Figure~\ref{fig:linkedskills} follows GPT-6.1 Sol on one classification layout under $H_0$ and $H_5$. The original executor made 87 model requests. With the final interface it made 17. Its first pick selected a green pepper with the left arm and reported holding from a measured finger gap of 46.6\,mm. A persistent note retained the outstanding object-to-basket assignments between calls. The comparison illustrates how a revision can change the work per model decision while respecting the same native execution budget.

\subsection{Performance on held-out tasks}
The final transfer panel covers Push T, Solve Equation, Stack Bowls, Place Between References, and Clear Keyboard Then Close Laptop. Each task has five ID layouts per executor. From $H_0$ to $H_5$, completions rise from 8 to 11 of 25 for Sol, from 3 to 8 for DeepSeek, and from 3 to 6 for MiniMax. Progress rises from 34.4 to 46.4, 19.2 to 32.0, and 18.6 to 24.0, respectively.

\FloatBarrier

\section{Conclusion}
RoboQuiz 1.0 evaluates judgments, forecasts, simulated execution, and hardware deployment with scores appropriate to each output. The track analyses show why these measures are complementary: good judgments can precede a failed action, an accurate forecast still requires a feasible correction, and a policy's simulation standing does not determine its hardware standing. RUA puts the Track~1 records to use. By revising the interface rather than the executor, it increases task completions for all three fixed models on held-out tasks. Evaluating an agent and improving how it acts can therefore use the same evidence: what it observed, what it did, and what happened to the task.

\quizcontributors
\FloatBarrier
\renewcommand{\bibsection}{\section*{\refname}\phantomsection\addcontentsline{toc}{section}{\refname}}
\bibliographystyle{unsrtnat}
\bibliography{paper}

\begin{thebibliography}{53}
\providecommand{\natexlab}[1]{#1}
\providecommand{\url}[1]{\texttt{#1}}
\expandafter\ifx\csname urlstyle\endcsname\relax
  \providecommand{\doi}[1]{doi: #1}\else
  \providecommand{\doi}{doi: \begingroup \urlstyle{rm}\Url}\fi

\bibitem[Majumdar et~al.(2024)Majumdar, Ajay, Zhang, Putta, Yenamandra, Henaff, Silwal, Mcvay, Maksymets, Arnaud, Yadav, Li, Newman, Sharma, Berges, Zhang, Agrawal, Bisk, Batra, Kalakrishnan, Meier, Paxton, Sax, and Rajeswaran]{majumdar2024openeqa}
Arjun Majumdar, Anurag Ajay, Xiaohan Zhang, Pranav Putta, Sriram Yenamandra, Mikael Henaff, Sneha Silwal, Paul Mcvay, Oleksandr Maksymets, Sergio Arnaud, Karmesh Yadav, Qiyang Li, Ben Newman, Mohit Sharma, Vincent Berges, Shiqi Zhang, Pulkit Agrawal, Yonatan Bisk, Dhruv Batra, Mrinal Kalakrishnan, Franziska Meier, Chris Paxton, Alexander Sax, and Aravind Rajeswaran.
\newblock {OpenEQA}: Embodied question answering in the era of foundation models.
\newblock In \emph{IEEE/CVF Conference on Computer Vision and Pattern Recognition (CVPR)}, 2024.
\newblock URL \url{https://openaccess.thecvf.com/content/CVPR2024/html/Majumdar_OpenEQA_Embodied_Question_Answering_in_the_Era_of_Foundation_Models_CVPR_2024_paper.html}.

\bibitem[Qin et~al.(2025)Qin, Shi, Yu, Wang, Zhou, Li, Yin, Liu, Sheng, Shao, Bai, and Zhang]{qin2025worldsimbench}
Yiran Qin, Zhelun Shi, Jiwen Yu, Xijun Wang, Enshen Zhou, Lijun Li, Zhenfei Yin, Xihui Liu, Lu~Sheng, Jing Shao, Lei Bai, and Ruimao Zhang.
\newblock {WorldSimBench}: Towards video generation models as world simulators.
\newblock In \emph{International Conference on Machine Learning (ICML)}, 2025.
\newblock URL \url{https://proceedings.mlr.press/v267/qin25f.html}.

\bibitem[Liu et~al.(2023)Liu, Zhu, Gao, Feng, Liu, Zhu, and Stone]{liu2023libero}
Bo~Liu, Yifeng Zhu, Chongkai Gao, Yihao Feng, Qiang Liu, Yuke Zhu, and Peter Stone.
\newblock {LIBERO}: Benchmarking knowledge transfer for lifelong robot learning.
\newblock In \emph{Advances in Neural Information Processing Systems (NeurIPS) Datasets and Benchmarks Track}, 2023.

\bibitem[Chen et~al.(2026{\natexlab{a}})Chen, Chen, Chen, Cai, Liu, Li, Liang, Lin, Ge, Gu, Deng, Guo, Nian, Xie, Chen, Su, Xu, Liu, Hu, Gao, Wang, Liang, Qin, Yang, Luo, and Mu]{chen2025robotwin2}
Tianxing Chen, Zanxin Chen, Baijun Chen, Zijian Cai, Yibin Liu, Zixuan Li, Qiwei Liang, Xianliang Lin, Yiheng Ge, Zhenyu Gu, Weiliang Deng, Yubin Guo, Tian Nian, Xuanbing Xie, Qiangyu Chen, Kailun Su, Tianling Xu, Guodong Liu, Mengkang Hu, Huan-Ang Gao, Kaixuan Wang, Zhixuan Liang, Yusen Qin, Xiaokang Yang, Ping Luo, and Yao Mu.
\newblock {RoboTwin 2.0}: A scalable data generator and benchmark with strong domain randomization for robust bimanual robotic manipulation.
\newblock In \emph{Proceedings of the 43rd International Conference on Machine Learning}, volume 306, pages 13673--13699, 2026{\natexlab{a}}.
\newblock URL \url{https://proceedings.mlr.press/v306/chen26j.html}.

\bibitem[Chen et~al.(2026{\natexlab{b}})Chen, Chen, Li, Tang, Su, Lu, Wan, Chen, Liu, Yan, Su, Dou, Wang, Zhang, Liu, Qin, Liang, Wu, Lin, Lin, Wang, He, Wu, Wu, Zhou, Lei, Yu, Ji, Jin, Lin, Li, Xiong, Xu, Li, Chai, Xie, Wang, Mu, Dong, Matusik, Ding, Ding, Luo, and Tomizuka]{robodojo2026}
Tianxing Chen, Yue Chen, Zixuan Li, Junyuan Tang, Kailun Su, Haoran Lu, Weijie Wan, Baijun Chen, Songling Liu, Haowen Yan, Honghao Su, Zhiyang Dou, Kaixuan Wang, Dandan Zhang, Yunze Liu, Yan Qin, Qiwei Liang, Qiwei Wu, Zijian Lin, Wenwei Lin, Yuran Wang, Minghua He, Tianshu Wu, Ruihai Wu, Jingquan Zhou, Kai-Chong Lei, Haibao Yu, Yuanfeng Ji, Weiyang Jin, Guanyu Lin, Xiaofan Li, Qi~Xiong, Renjing Xu, Zhongyu Li, Wenhao Chai, Enze Xie, Ziwei Wang, Yao Mu, Hao Dong, Wojciech Matusik, Mingyu Ding, Wenbo Ding, Ping Luo, and Masayoshi Tomizuka.
\newblock {RoboDojo}: A unified sim-and-real benchmark for comprehensive evaluation of generalist robot manipulation policies.
\newblock \emph{arXiv preprint arXiv:2607.04434}, 2026{\natexlab{b}}.
\newblock URL \url{https://arxiv.org/abs/2607.04434}.

\bibitem[Li et~al.(2026{\natexlab{a}})Li, Xu, Su, et~al.]{li2026embodiverse}
Chengyang Li, Bai Xu, Chi Su, et~al.
\newblock {EmbodiVerse}: Benchmarking general physical intelligence for open-world embodiments.
\newblock \emph{arXiv preprint arXiv:2612.04362}, 2026{\natexlab{a}}.
\newblock URL \url{https://arxiv.org/abs/2612.04362}.

\bibitem[Ouyang et~al.(2026)Ouyang, Wu, Wang, Zhang, Wei, Jiang, Zhang, Guo, Chen, Song, Zou, Li, Ding, Fan, Wang, Qin, Ju, Tang, and Zhang]{ouyang2026roboexam}
Weimin Ouyang, Jixian Wu, Ziyi Wang, Yi~Zhang, Xiaobao Wei, Hao Jiang, Bohua Zhang, Yichen Guo, Sixiang Chen, Zhimo Song, Shilong Zou, Haoran Li, Yang Ding, Meihao Fan, Tinghao Wang, Zhiyuan Qin, Xiaozhu Ju, Jian Tang, and Shanghang Zhang.
\newblock {RoboExam}: A shared-task benchmark for robotic components and systems, 2026.
\newblock URL \url{https://arxiv.org/abs/2612.15228}.

\bibitem[Zhang et~al.(2026{\natexlab{a}})Zhang, Ouyang, Zhang, Wei, Cao, Tang, Wu, Xie, Wang, Song, Wang, Qin, Dai, Zhang, Zhou, Zhao, Ju, Tang, and Zhang]{zhang2026e2rua}
Bohua Zhang, Weimin Ouyang, Yi~Zhang, Xiaobao Wei, Jiajun Cao, Kai Tang, Jixian Wu, Jing Xie, Ziyi Wang, Zhimo Song, Tinghao Wang, Zhiyuan Qin, Yong Dai, Jingming Zhang, Shiji Zhou, Fangyuan Zhao, Xiaozhu Ju, Jian Tang, and Shanghang Zhang.
\newblock {e2RUA}: Evaluating and evolving vision-language robot-use agents, 2026{\natexlab{a}}.
\newblock URL \url{https://arxiv.org/abs/2612.10501}.

\bibitem[Wang et~al.(2026{\natexlab{a}})Wang, Wang, Chen, Zhang, Gui, Wang, Chen, Xiao, Huang, Zhang, Li, Wang, Kim, Sun, Deng, Hou, Zhu, Liu, Xing, Yao, Fan, Liu, Song, Abbeel, Fei-Fei, Wu, Zhu, Shi, Zhang, and Li]{wang2026efe}
Kangrui Wang, Qineng Wang, Changhe Chen, Pingyue Zhang, Chi Gui, Feishi Wang, Canyu Chen, Wenli Xiao, Xiaoyu Huang, Tonghe Zhang, Linjie Li, Zihan Wang, Minyeong Kim, Yiyou Sun, Mingkai Deng, Jinyu Hou, Qi~Zhu, Han Liu, Eric~P. Xing, Huaxiu Yao, Zhiwen Fan, Yuejiang Liu, Dawn Song, Pieter Abbeel, Li~Fei-Fei, Jiajun Wu, Yuke Zhu, Guanya Shi, Ruohan Zhang, and Manling Li.
\newblock {Embodied First Exam}.
\newblock \emph{arXiv preprint arXiv:2611.12177}, 2026{\natexlab{a}}.
\newblock URL \url{https://arxiv.org/abs/2611.12177}.

\bibitem[{Robots' Last Exam}(2026)]{robotslastexam2026}
{Robots' Last Exam}.
\newblock {Robots' Last Exam}, 2026.
\newblock URL \url{https://robots-last-exam.com/}.

\bibitem[Ni et~al.(2025)Ni, Zhang, Li, Yuan, Zhang, Liu, Han, Kou, Ma, Qiao, {Arcos Bravo}, Wang, Hu, Zhang, Yao, Li, Zhang, Wen, Chen, Liang, Lin, He, Bou-Ammar, Wang, Xu, Deng, Luo, Jiang, Pan, Gao, Zafeiriou, Peters, Zhuang, Zhang, Zheng, Tang, and Hao]{ni2025embodiedarena}
Fei Ni, Min Zhang, Pengyi Li, Yifu Yuan, Lingfeng Zhang, Yuecheng Liu, Peilong Han, Longxin Kou, Shaojin Ma, Jinbin Qiao, David~Gamaliel {Arcos Bravo}, Yuening Wang, Xiao Hu, Zhanguang Zhang, Xianze Yao, Yutong Li, Zhao Zhang, Ying Wen, Ying-Cong Chen, Xiaodan Liang, Liang Lin, Bin He, Haitham Bou-Ammar, He~Wang, Huazhe Xu, Jiankang Deng, Shan Luo, Shuqiang Jiang, Wei Pan, Yang Gao, Stefanos Zafeiriou, Jan Peters, Yuzheng Zhuang, Yingxue Zhang, Yan Zheng, Hongyao Tang, and Jianye Hao.
\newblock {Embodied Arena}: A comprehensive, unified, and evolving evaluation platform for embodied ai.
\newblock \emph{arXiv preprint arXiv:2509.15273}, 2025.
\newblock URL \url{https://arxiv.org/abs/2509.15273}.

\bibitem[Sermanet et~al.(2024)Sermanet, Ding, Zhao, Xia, Dwibedi, Gopalakrishnan, Chan, Dulac-Arnold, Maddineni, Joshi, Florence, Han, Baruch, Lu, Mirchandani, Xu, Sanketi, Hausman, Shafran, Ichter, and Cao]{sermanet2023robovqa}
Pierre Sermanet, Tianli Ding, Jeffrey Zhao, Fei Xia, Debidatta Dwibedi, Keerthana Gopalakrishnan, Christine Chan, Gabriel Dulac-Arnold, Sharath Maddineni, Nikhil~J Joshi, Pete Florence, Wei Han, Robert Baruch, Yao Lu, Suvir Mirchandani, Peng Xu, Pannag Sanketi, Karol Hausman, Izhak Shafran, Brian Ichter, and Yuan Cao.
\newblock {RoboVQA}: Multimodal long-horizon reasoning for robotics.
\newblock In \emph{IEEE International Conference on Robotics and Automation (ICRA)}, pages 645--652, 2024.

\bibitem[Yang et~al.(2025)Yang, Chen, Zhang, Zhao, Qian, Wang, Wang, Koripella, Movahedi, Li, Ji, Zhang, and Zhang]{yang2025embodiedbench}
Rui Yang, Hanyang Chen, Junyu Zhang, Mark Zhao, Cheng Qian, Kangrui Wang, Qineng Wang, Teja~Venkat Koripella, Marziyeh Movahedi, Manling Li, Heng Ji, Huan Zhang, and Tong Zhang.
\newblock {EmbodiedBench}: Comprehensive benchmarking multi-modal large language models for vision-driven embodied agents.
\newblock In \emph{International Conference on Machine Learning (ICML)}, 2025.
\newblock URL \url{https://proceedings.mlr.press/v267/yang25f.html}.

\bibitem[Zhang et~al.(2025)Zhang, Xu, Liu, Yu, Li, Gao, Fei, Yin, Wu, Jiang, and Qiu]{zhang2025vlabench}
Shiduo Zhang, Zhe Xu, Peiju Liu, Xiaopeng Yu, Yuan Li, Qinghui Gao, Zhaoye Fei, Zhangyue Yin, Zuxuan Wu, Yu-Gang Jiang, and Xipeng Qiu.
\newblock {VLABench}: A large-scale benchmark for language-conditioned robotics manipulation with long-horizon reasoning tasks.
\newblock In \emph{IEEE/CVF International Conference on Computer Vision (ICCV)}, 2025.
\newblock URL \url{https://openaccess.thecvf.com/content/ICCV2025/papers/Zhang_VLABench_A_Large-Scale_Benchmark_for_Language-Conditioned_Robotics_Manipulation_with_Long-Horizon_ICCV_2025_paper.pdf}.

\bibitem[Chen et~al.(2026{\natexlab{c}})Chen, Liu, Wu, Guo, Wang, Li, Qian, Co, Chen, Cao, Li, Zhai, Tang, and Zhang]{chen2026worldecho}
Sixiang Chen, Jiaming Liu, Jixian Wu, Yichen Guo, Tinghao Wang, QR~Li, Siyuan Qian, Peterson Co, Hao Chen, Jiajun Cao, Zhoujian Li, Lingfei Zhai, Jian Tang, and Shanghang Zhang.
\newblock Do robotic world models really follow actions? {D}iagnosing and aligning action-conditioned generation for policy learning.
\newblock \emph{arXiv preprint arXiv:2608.24885}, 2026{\natexlab{c}}.

\bibitem[Zhang et~al.(2026{\natexlab{b}})Zhang, Jiang, Dai, Lu, Uzunoglu, Zhang, Wei, Wang, Patel, Liang, Khashabi, Peng, Chellappa, Shu, Yuille, Du, and Chen]{zhang2026worldinworld}
Jiahan Zhang, Muqing Jiang, Nanru Dai, Taiming Lu, Arda Uzunoglu, Shunchi Zhang, Yana Wei, Jiahao Wang, Vishal~M. Patel, Paul~Pu Liang, Daniel Khashabi, Cheng Peng, Rama Chellappa, Tianmin Shu, Alan Yuille, Yilun Du, and Jieneng Chen.
\newblock {World-in-World}: World models in a closed-loop world.
\newblock In \emph{International Conference on Learning Representations (ICLR)}, 2026{\natexlab{b}}.
\newblock URL \url{https://arxiv.org/abs/2510.18135}.

\bibitem[Lu et~al.(2023)Lu, Xu, Wei, Xie, Tomizuka, Keutzer, and Zhang]{lu2023ov3det}
Yuheng Lu, Chenfeng Xu, Xiaobao Wei, Xiaodong Xie, Masayoshi Tomizuka, Kurt Keutzer, and Shanghang Zhang.
\newblock Open-vocabulary point-cloud object detection without 3d annotation.
\newblock In \emph{Proceedings of the IEEE/CVF Conference on Computer Vision and Pattern Recognition}, pages 1190--1199, 2023.
\newblock URL \url{https://openaccess.thecvf.com/content/CVPR2023/html/Lu_Open-Vocabulary_Point-Cloud_Object_Detection_Without_3D_Annotation_CVPR_2023_paper.html}.

\bibitem[Wang et~al.(2025)Wang, Wei, Zhang, Li, Bai, Li, Lu, Zheng, and Zhang]{wang2025embodiedocc}
Hao Wang, Xiaobao Wei, Xiaoan Zhang, Jianing Li, Chengyu Bai, Ying Li, Ming Lu, Wenzhao Zheng, and Shanghang Zhang.
\newblock {EmbodiedOcc++: Boosting Embodied 3D Occupancy Prediction with Plane Regularization and Uncertainty Sampler}.
\newblock \emph{arXiv preprint arXiv:2504.09540}, 2025.
\newblock URL \url{https://arxiv.org/abs/2504.09540}.

\bibitem[Wei et~al.(2023)Wei, Zhang, Wu, Liu, Lu, Guo, and Zhang]{wei2023nto3d}
Xiaobao Wei, Renrui Zhang, Jiarui Wu, Jiaming Liu, Ming Lu, Yandong Guo, and Shanghang Zhang.
\newblock {NTO3D: Neural Target Object 3D Reconstruction with Segment Anything}.
\newblock \emph{arXiv preprint arXiv:2309.12790}, 2023.
\newblock URL \url{https://arxiv.org/abs/2309.12790}.

\bibitem[Wei et~al.(2025)Wei, Zhang, Wang, Wuwu, Lu, Zheng, and Zhang]{wei2025omniindoor3d}
Xiaobao Wei, Xiaoan Zhang, Hao Wang, Qingpo Wuwu, Ming Lu, Wenzhao Zheng, and Shanghang Zhang.
\newblock {OmniIndoor3D: Comprehensive Indoor 3D Reconstruction}.
\newblock \emph{arXiv preprint arXiv:2505.20610}, 2025.
\newblock URL \url{https://arxiv.org/abs/2505.20610}.

\bibitem[Wang et~al.(2024)Wang, Wei, Lu, and Kang]{wang2024plgs}
Yu~Wang, Xiaobao Wei, Ming Lu, and Guoliang Kang.
\newblock {PLGS: Robust Panoptic Lifting with 3D Gaussian Splatting}.
\newblock \emph{arXiv preprint arXiv:2410.17505}, 2024.
\newblock URL \url{https://arxiv.org/abs/2410.17505}.

\bibitem[Wei et~al.(2024{\natexlab{a}})Wei, Chen, Li, Lu, Chen, and Tian]{wei2024gazegaussian}
Xiaobao Wei, Peng Chen, Guangyu Li, Ming Lu, Hui Chen, and Feng Tian.
\newblock {GazeGaussian: High-Fidelity Gaze Redirection with 3D Gaussian Splatting}.
\newblock \emph{arXiv preprint arXiv:2411.12981}, 2024{\natexlab{a}}.
\newblock URL \url{https://arxiv.org/abs/2411.12981}.

\bibitem[Yu et~al.(2022)Yu, Liu, Wei, Zhou, Nakata, Gudovskiy, Okuno, Li, Keutzer, and Zhang]{yu2022mttrans}
Jinze Yu, Jiaming Liu, Xiaobao Wei, Haoyi Zhou, Yohei Nakata, Denis Gudovskiy, Tomoyuki Okuno, Jianxin Li, Kurt Keutzer, and Shanghang Zhang.
\newblock {MTTrans: Cross-Domain Object Detection with Mean-Teacher Transformer}.
\newblock \emph{arXiv preprint arXiv:2205.01643}, 2022.
\newblock URL \url{https://arxiv.org/abs/2205.01643}.

\bibitem[Wei et~al.(2024{\natexlab{b}})Wei, Wuwu, Zhao, Wu, Huang, Lu, MA, and Zhang]{wei2024emd}
Xiaobao Wei, Qingpo Wuwu, Zhongyu Zhao, Zhuangzhe Wu, Nan Huang, Ming Lu, Ningning MA, and Shanghang Zhang.
\newblock {EMD: Explicit Motion Modeling for High-Quality Street Gaussian Splatting}.
\newblock \emph{arXiv preprint arXiv:2411.15582}, 2024{\natexlab{b}}.
\newblock URL \url{https://arxiv.org/abs/2411.15582}.

\bibitem[Huang et~al.(2024)Huang, Wei, Zheng, An, Lu, Zhan, Tomizuka, Keutzer, and Zhang]{huang2024s3gaussian}
Nan Huang, Xiaobao Wei, Wenzhao Zheng, Pengju An, Ming Lu, Wei Zhan, Masayoshi Tomizuka, Kurt Keutzer, and Shanghang Zhang.
\newblock {$\textit{S}^3$Gaussian: Self-Supervised Street Gaussians for Autonomous Driving}.
\newblock \emph{arXiv preprint arXiv:2405.20323}, 2024.
\newblock URL \url{https://arxiv.org/abs/2405.20323}.

\bibitem[Zeng et~al.(2025)Zeng, Wu, Xiong, Wei, Guo, Zhu, Ho, Zhou, Zeng, Lu, Sun, Wang, Chen, Ye, and Zhang]{zeng2025dream4drive}
Kai Zeng, Zhanqian Wu, Kaixin Xiong, Xiaobao Wei, Xiangyu Guo, Zhenxin Zhu, Kalok Ho, Lijun Zhou, Bohan Zeng, Ming Lu, Haiyang Sun, Bing Wang, Guang Chen, Hangjun Ye, and Wentao Zhang.
\newblock {Rethinking Driving World Model as Synthetic Data Generator for Perception Tasks}.
\newblock \emph{arXiv preprint arXiv:2510.19195}, 2025.
\newblock URL \url{https://arxiv.org/abs/2510.19195}.

\bibitem[Cao et~al.(2026{\natexlab{a}})Cao, Zhang, Wei, Huang, Wang, Zhang, Jia, Mao, Wang, Liu, Zhou, Wang, and Zhang]{cao2026evodrivevla}
Jiajun Cao, Xiaoan Zhang, Xiaobao Wei, Liyuqiu Huang, Zijian Wang, Hanzhen Zhang, Zhengyu Jia, Wei Mao, Hao Wang, Xianming Liu, Shuchang Zhou, Yang Wang, and Shanghang Zhang.
\newblock {EvoDriveVLA: Evolving Driving VLA Models via Collaborative Perception-Planning Distillation}.
\newblock \emph{arXiv preprint arXiv:2603.09465}, 2026{\natexlab{a}}.
\newblock URL \url{https://arxiv.org/abs/2603.09465}.

\bibitem[Hu et~al.(2025)Hu, Lu, and Clune]{hu2024adas}
Shengran Hu, Cong Lu, and Jeff Clune.
\newblock Automated design of agentic systems.
\newblock In \emph{International Conference on Learning Representations (ICLR)}, pages 21344--21377, 2025.

\bibitem[Agrawal et~al.(2026)Agrawal, Tan, Soylu, Ziems, Khare, Opsahl-Ong, Singhvi, Shandilya, Ryan, Jiang, Potts, Sen, Dimakis, Stoica, Klein, Zaharia, and Khattab]{agrawal2025gepa}
Lakshya~A Agrawal, Shangyin Tan, Dilara Soylu, Noah Ziems, Rishi Khare, Krista Opsahl-Ong, Arnav Singhvi, Herumb Shandilya, Michael~J Ryan, Meng Jiang, Christopher Potts, Koushik Sen, Alex Dimakis, Ion Stoica, Dan Klein, Matei Zaharia, and Omar Khattab.
\newblock {GEPA}: Reflective prompt evolution can outperform reinforcement learning.
\newblock In \emph{International Conference on Learning Representations (ICLR)}, pages 8479--8565, 2026.

\bibitem[Lee et~al.(2026)Lee, Nair, Zhang, Lee, Khattab, and Finn]{lee2026metaharness}
Yoonho Lee, Roshen Nair, Qizheng Zhang, Kangwook Lee, Omar Khattab, and Chelsea Finn.
\newblock {Meta-Harness}: End-to-end optimization of model harnesses.
\newblock \emph{arXiv preprint arXiv:2603.28052}, 2026.

\bibitem[Yu et~al.(2026)Yu, Li, Li, Yan, Peng, Zhong, Xin, Yao, Tian, and Li]{yu2026robodoctor}
Heyang Yu, Haomin Li, Sihang Li, Jixin Yan, Shiyun Peng, Wanqi Zhong, Tianyu Xin, Yuan Yao, Xiaoyu Tian, and Yiming Li.
\newblock {RoboDoctor}: Training-free recursive self-improvement for robot policies.
\newblock \emph{arXiv preprint arXiv:2610.35604}, 2026.

\bibitem[{Galbot Team}(2026)]{galbot2026astra}
{Galbot Team}.
\newblock Systematically exploring the capabilities of {GPT-6 Astra} as embodied policies.
\newblock \emph{arXiv preprint arXiv:2609.38537}, 2026.
\newblock URL \url{https://arxiv.org/abs/2609.38537}.

\bibitem[Cao et~al.(2026{\natexlab{b}})Cao, Tang, Zhang, Qian, Li, Ju, Wei, Liu, Ding, Chen, Sun, Qian, Wang, Wu, Guo, Zhang, Zou, Qin, Dai, Tang, and Zhang]{cao2026law}
Jiajun Cao, Kai Tang, Bohua Zhang, Zezhong Qian, Ying Li, Xiaozhu Ju, Xiaobao Wei, Jiaming Liu, Yang Ding, Sixiang Chen, Yiding Sun, Siyuan Qian, Tinghao Wang, Jixian Wu, Yichen Guo, Yi~Zhang, Shilong Zou, Zhiyuan Qin, Yong Dai, Jian Tang, and Shanghang Zhang.
\newblock {LAW}: Unifying language, action, and world modeling for agentic physical intelligence.
\newblock \emph{arXiv preprint arXiv:2610.23334}, 2026{\natexlab{b}}.

\bibitem[Li et~al.(2026{\natexlab{b}})Li, Wei, Cao, Wang, Chi, Bai, Sun, Li, Zhang, Jia, Tang, Han, and Zhang]{li2026wam4d}
Ying Li, Xiaobao Wei, Jiajun Cao, Hao Wang, Xiaowei Chi, Chengyu Bai, Qianpu Sun, Jiajun Li, Xiaojie Zhang, Peidong Jia, Jian Tang, Sirui Han, and Shanghang Zhang.
\newblock {WAM4D: Fast 4D World Action Model via Spatial Register Tokens}.
\newblock \emph{arXiv preprint arXiv:2606.14048}, 2026{\natexlab{b}}.
\newblock URL \url{https://arxiv.org/abs/2606.14048}.

\bibitem[Bai et~al.(2026)Bai, Jia, Guo, Wang, Ma, Zhao, Fan, Wei, Chen, Wang, Li, Ju, Tang, and Zhang]{bai2026ioi}
Chengyu Bai, Peidong Jia, Tiecheng Guo, Yukai Wang, Rui Ma, Fangyuan Zhao, Chunkai Fan, Xiaobao Wei, Jintao Chen, Hao Wang, Ying Li, Xiaozhu Ju, Jian Tang, and Shanghang Zhang.
\newblock {IOI: Decoupling Kinematics and Physics for Interactive World Models}.
\newblock \emph{arXiv preprint arXiv:2606.23296}, 2026.
\newblock URL \url{https://arxiv.org/abs/2606.23296}.

\bibitem[Li et~al.(2025{\natexlab{a}})Li, Wei, Chi, Li, Zhao, Wang, Ma, Lu, and Zhang]{li2025manipdreamer}
Ying Li, Xiaobao Wei, Xiaowei Chi, Yuming Li, Zhongyu Zhao, Hao Wang, Ningning Ma, Ming Lu, and Shanghang Zhang.
\newblock {ManipDreamer: Boosting Robotic Manipulation World Model with Action Tree and Visual Guidance}.
\newblock \emph{arXiv preprint arXiv:2504.16464}, 2025{\natexlab{a}}.
\newblock URL \url{https://arxiv.org/abs/2504.16464}.

\bibitem[Li et~al.(2025{\natexlab{b}})Li, Wei, Chi, Li, Zhao, Wang, Ma, Lu, Han, and Zhang]{li2025manipdreamer3d}
Ying Li, Xiaobao Wei, Xiaowei Chi, Yuming Li, Zhongyu Zhao, Hao Wang, Ningning Ma, Ming Lu, Sirui Han, and Shanghang Zhang.
\newblock {ManipDreamer3D: Synthesizing Plausible Robotic Manipulation Video with Occupancy-aware 3D Trajectory}.
\newblock \emph{arXiv preprint arXiv:2509.05314}, 2025{\natexlab{b}}.
\newblock URL \url{https://arxiv.org/abs/2509.05314}.

\bibitem[Bi et~al.(2026)Bi, Tan, Xie, Wang, Huang, Liu, Zhao, Feng, Xiang, Rong, Zhao, Liu, Su, Ma, Su, and Zhu]{bi2025motus}
Hongzhe Bi, Hengkai Tan, Shenghao Xie, Zeyuan Wang, Shuhe Huang, Haitian Liu, Ruowen Zhao, Yao Feng, Chendong Xiang, Yinze Rong, Hongyan Zhao, Hanyu Liu, Zhizhong Su, Lei Ma, Hang Su, and Jun Zhu.
\newblock Motus: A unified latent action world model.
\newblock In \emph{IEEE/CVF Conference on Computer Vision and Pattern Recognition (CVPR)}, 2026.
\newblock URL \url{https://arxiv.org/abs/2512.13030}.

\bibitem[Guo et~al.(2026)Guo, Shi, Chen, and Finn]{guo2026ctrlworld}
Yanjiang Guo, Lucy~Xiaoyang Shi, Jianyu Chen, and Chelsea Finn.
\newblock {Ctrl-World}: A controllable generative world model for robot manipulation.
\newblock In \emph{International Conference on Learning Representations (ICLR)}, 2026.
\newblock URL \url{https://ctrl-world.github.io/}.

\bibitem[Li et~al.(2026{\natexlab{c}})Li, Zhang, Luo, Yang, Wang, Han, Yu, Gao, Xue, Zhu, Shen, and Xu]{li2026lingbotva}
Lin Li, Qihang Zhang, Yiming Luo, Shuai Yang, Ruilin Wang, Fei Han, Mingrui Yu, Zelin Gao, Nan Xue, Xing Zhu, Yujun Shen, and Yinghao Xu.
\newblock Causal world modeling for robot control.
\newblock \emph{arXiv preprint arXiv:2601.21998}, 2026{\natexlab{c}}.
\newblock URL \url{https://arxiv.org/abs/2601.21998}.

\bibitem[Zou et~al.(2026)Zou, Zhang, Zhang, Huang, Zhang, Ding, Dong, Liao, Dai, Tang, and Ju]{zou2026pelicansim}
Shilong Zou, Shilin Zhang, Yingji Zhang, Yuhang Huang, Yi~Zhang, Zeyuan Ding, Han Dong, Junwei Liao, Yong Dai, Jian Tang, and Xiaozhu Ju.
\newblock {Pelican-Sim} 1.0: A general world model simulator for embodied intelligence.
\newblock \emph{arXiv preprint arXiv:2609.12036}, 2026.
\newblock URL \url{https://arxiv.org/abs/2609.12036}.

\bibitem[Zhu et~al.(2025)Zhu, Wu, Guo, Liu, Cheang, and Kong]{zhu2025irasim}
Fangqi Zhu, Hongtao Wu, Song Guo, Yuxiao Liu, Chilam Cheang, and Tao Kong.
\newblock {IRASim}: A fine-grained world model for robot manipulation.
\newblock In \emph{Proceedings of the IEEE/CVF International Conference on Computer Vision}, 2025.
\newblock URL \url{https://openaccess.thecvf.com/content/ICCV2025/html/Zhu_IRASim_A_Fine-Grained_World_Model_for_Robot_Manipulation_ICCV_2025_paper.html}.

\bibitem[Tan et~al.(2025)Tan, Feng, Mao, Huang, Liu, Hao, Su, and Zhu]{tan2025anypos}
Hengkai Tan, Yao Feng, Xinyi Mao, Shuhe Huang, Guodong Liu, Zhongkai Hao, Hang Su, and Jun Zhu.
\newblock {AnyPos}: Automated task-agnostic actions for bimanual manipulation.
\newblock \emph{arXiv preprint arXiv:2507.12768}, 2025.
\newblock URL \url{https://arxiv.org/abs/2507.12768}.

\bibitem[Si et~al.(2026)Si, Bi, Yang, Ni, Huang, Wang, Jiang, Zhang, Ruan, Zhang, Wang, Li, Feng, Dong, and Zhou]{si2026pyrualean}
Ruiyang Si, Jianxin Bi, Shunyu Yang, Rui Ni, Wenbo Huang, Qiang Wang, Shulong Jiang, Yintianrun Zhang, Feixiang Ruan, Kewei Zhang, Duomin Wang, Xiuyu Li, Haiwen Feng, Zhen Dong, and Daquan Zhou.
\newblock {Fewer Tokens, Better Action: GPT-6 Astra Robot Agents with 14\% Higher Success Rate but 65\% Fewer Tokens}.
\newblock \emph{arXiv preprint arXiv:2610.01939}, 2026.
\newblock URL \url{https://arxiv.org/abs/2610.01939}.

\bibitem[Wang et~al.(2026{\natexlab{b}})Wang, Wei, He, Bai, Fan, Cao, Chen, Li, Rong, Lu, Ju, Tang, and Zhang]{wang2026vega}
Hao Wang, Xiaobao Wei, Jingyang He, Chengyu Bai, Chun-Kai Fan, Jiajun Cao, Jintao Chen, Ying Li, Shanyu Rong, Ming Lu, Xiaozhu Ju, Jian Tang, and Shanghang Zhang.
\newblock {VEGA: Visual Encoder Grounding Alignment for Spatially-Aware Vision-Language-Action Models}.
\newblock \emph{arXiv preprint arXiv:2605.10485}, 2026{\natexlab{b}}.
\newblock URL \url{https://arxiv.org/abs/2605.10485}.

\bibitem[Wu et~al.(2026)Wu, Wei, Wang, Dong, Li, Wuwu, Lu, Zhan, and Zhao]{wu2026graspfom}
Dongli Wu, Xiaobao Wei, Hao Wang, Qiaochu Dong, Ying Li, Qingpo Wuwu, Ming Lu, Fangneng Zhan, and Wufan Zhao.
\newblock {GraspFoM: Towards Reconstruction-Driven Robotic Grasping with 3D Foundation Priors}.
\newblock \emph{arXiv preprint arXiv:2606.08440}, 2026.
\newblock URL \url{https://arxiv.org/abs/2606.08440}.

\bibitem[Liu et~al.(2026)Liu, Dong, Ye, Yuan, Jiang, Yang, Cao, Liu, Sun, Guo, Liu, Ke, Pan, Wu, Cheng, Ren, Zhang, Cui, Zhao, Zhang, Xu, Yang, Zhang, Niu, Zhu, Zhang, and Zhao]{liu2026g05}
Yicheng Liu, Zibin Dong, Baijun Ye, Tianyuan Yuan, Tao Jiang, Anqi Yang, Shicheng Cao, Haonan Liu, Yue Sun, Zihan Guo, Xiao Liu, Dong Ke, Changxun Pan, Chenru Wu, Tailai Cheng, Xiaoshu Ren, Xinlei Zhang, Jianning Cui, Zijie Zhao, Haoyu Zhang, Kaiming Xu, Haodong Yang, Bowen Zhang, Jiahui Niu, Shaoting Zhu, Shiduo Zhang, and Hang Zhao.
\newblock {G0.5: One Autoregressive Stream for Robot Reasoning and Action}.
\newblock \emph{arXiv preprint arXiv:2608.11739}, 2026.
\newblock URL \url{https://arxiv.org/abs/2608.11739}.

\bibitem[Zhang et~al.(2026{\natexlab{c}})Zhang, Xiang, Lin, Huang, Wang, Zhong, Dong, Wu, Rao, Zhang, He, Chen, Huang, Chen, Su, Yu, Wang, Zhu, Teng, Guo, Zhang, Liu, Wang, Lu, Hu, and Zhang]{zhang2026hyvla}
He~Zhang, Lingzhu Xiang, Haitao Lin, Zeyu Huang, Minghui Wang, Dingyan Zhong, Yubo Dong, Yihao Wu, Yongming Rao, Dongsheng Zhang, Wanjia He, Ling Chen, Kai Huang, Jiahao Chen, Sichang Su, Xumin Yu, Ziyi Wang, Chengwei Zhu, Xiao Teng, Yuchun Guo, Yufeng Zhang, Yuandong Liu, Rui Wang, Zisheng Lu, Han Hu, and Zhengyou Zhang.
\newblock {Hy-Embodied-0.5-VLA: From Vision-Language-Action Models to a Real-World Robot Learning Stack}.
\newblock \emph{arXiv preprint arXiv:2606.14409}, 2026{\natexlab{c}}.
\newblock URL \url{https://arxiv.org/abs/2606.14409}.

\bibitem[Zheng et~al.(2026)Zheng, Li, Wang, Liu, Kang, Feng, Zheng, Zou, Chen, Zeng, Zhang, Pang, Liu, Wang, and Zhan]{zheng2026xvla}
Jinliang Zheng, Jianxiong Li, Zhihao Wang, Dongxiu Liu, Xirui Kang, Yuchun Feng, Yinan Zheng, Jiayin Zou, Yilun Chen, Jia Zeng, Ya-Qin Zhang, Jiangmiao Pang, Jingjing Liu, Tai Wang, and Xianyuan Zhan.
\newblock {X-VLA: Soft-Prompted Transformer as Scalable Cross-Embodiment Vision-Language-Action Model}.
\newblock In \emph{International Conference on Learning Representations (ICLR)}, 2026.
\newblock URL \url{https://arxiv.org/abs/2510.10274}.

\bibitem[Black et~al.(2025)Black, Brown, Darpinian, Dhabalia, Driess, Esmail, Equi, Finn, Fusai, Galliker, Ghosh, Groom, Hausman, Ichter, Jakubczak, Jones, Ke, LeBlanc, Levine, Li-Bell, Mothukuri, Nair, Pertsch, Ren, Shi, Smith, Springenberg, Stachowicz, Tanner, Vuong, Walke, Walling, Wang, Yu, and Zhilinsky]{physical2025pi05}
Kevin Black, Noah Brown, James Darpinian, Karan Dhabalia, Danny Driess, Adnan Esmail, Michael Equi, Chelsea Finn, Niccolo Fusai, Manuel~Y. Galliker, Dibya Ghosh, Lachy Groom, Karol Hausman, Brian Ichter, Szymon Jakubczak, Tim Jones, Liyiming Ke, Devin LeBlanc, Sergey Levine, Adrian Li-Bell, Mohith Mothukuri, Suraj Nair, Karl Pertsch, Allen~Z. Ren, Lucy~Xiaoyang Shi, Laura Smith, Jost~Tobias Springenberg, Kyle Stachowicz, James Tanner, Quan Vuong, Homer Walke, Anna Walling, Haohuan Wang, Lili Yu, and Ury Zhilinsky.
\newblock {$\pi_{0.5}$: a Vision-Language-Action Model with Open-World Generalization}.
\newblock In \emph{Conference on Robot Learning (CoRL)}, 2025.
\newblock URL \url{https://proceedings.mlr.press/v305/black25a.html}.

\bibitem[{Dexmal}(2026)]{dexmal2026opendm}
{Dexmal}.
\newblock {DM0.5}: An open-world foundation model for general-purpose embodied intelligence.
\newblock Technical blog and open-source release (OpenDM), 2026.
\newblock URL \url{https://github.com/dexmal/opendm}.
\newblock Released July 2026.

\bibitem[Wang et~al.(2026{\natexlab{c}})Wang, Huang, Li, Zhang, Liang, Jin, Chen, Chi, Zhou, Yu, Wang, Rui, Yao, Yuan, Shen, Zhu, Zhu, Gao, Chi, He, Zhang, Dong, Shao, and Zhao]{wang2026openwam}
Yuran Wang, Siqiao Huang, Mingleyang Li, Chenhao Zhang, Jiaqi Liang, Weiyang Jin, Yue Chen, Xuemin Chi, Donghao Zhou, Qize Yu, Yu-Kai Wang, Yuhan Rui, Shenzhe Yao, Zhen Yuan, Zhenhao Shen, Kefei Zhu, Zijie Zhu, Ning Gao, Xiaowei Chi, Guanqi He, Shanghang Zhang, Hao Dong, Lin Shao, and Hang Zhao.
\newblock {OpenWAM}: An open, modular exploration towards systematic world-action model pretraining.
\newblock \emph{arXiv preprint arXiv:2609.07398}, 2026{\natexlab{c}}.
\newblock URL \url{https://arxiv.org/abs/2609.07398}.

\bibitem[Yuan et~al.(2026)Yuan, Dong, Liu, and Zhao]{yuan2026fastwam}
Tianyuan Yuan, Zibin Dong, Yicheng Liu, and Hang Zhao.
\newblock {Fast-WAM}: Do world action models need test-time future imagination?
\newblock In \emph{Advances in Neural Information Processing Systems (NeurIPS)}, 2026.
\newblock URL \url{https://arxiv.org/abs/2603.16666}.

\end{thebibliography}
\end{document}